\documentclass[11pt]{article}

\usepackage[preprint]{acl}

\usepackage{times}
\usepackage{latexsym}
\usepackage[T1]{fontenc}
\usepackage[utf8]{inputenc}
\usepackage{microtype}
\usepackage{inconsolata}

\usepackage{graphicx}
\usepackage{amsmath}
\usepackage{amssymb}
\usepackage{amsthm}
\usepackage{mathtools}
\usepackage{booktabs}
\usepackage{colortbl}
\usepackage{xcolor}
\usepackage{multirow}
\usepackage{array}
\usepackage{algorithm}
\usepackage{algpseudocode}
\usepackage[most]{tcolorbox}
\definecolor{bgcolor}{RGB}{242,243,245}
\definecolor{bayesred}{HTML}{8C0000}
\definecolor{gaintint}{HTML}{FBF1F0}
\definecolor{navyaccent}{HTML}{2C486A}

\newtheorem{theorem}{Theorem}
\newtheorem{proposition}{Proposition}

\newtheorem{assumption}{Assumption}

\newcommand{\bestmetric}[1]{\textbf{#1}}
\newcommand{\gain}[1]{\cellcolor{gaintint}#1}

\title{Bayesian-RUA: Posterior-Guided Epistemic Control Across Robot-Use Agents}

\author{
\bf Xiaojun Wu$^{\ast\ 1,2}$,
Cehao Yang$^{\ast\ 1,2}$, \\
\bf Chengjin Xu$^{1,3}$,
Jia Li$^{\dagger\ 2}$,
Jian Guo$^{\dagger\ 1}$
\\
\\
$^{1}$IDEA Research \\
$^{2}$The Hong Kong University of Science and Technology (Guangzhou) \\
$^{3}$DataArcTech Ltd.
}

\begin{document}
\maketitle
{
  \renewcommand{\thefootnote}%
    {\fnsymbol{footnote}}
  \footnotetext[1]{Equal Contribution}
  \footnotetext[2]{Corresponding Author}
}

\begin{abstract}
Robot-Use Agents (RUAs) control physical manipulators by coupling vision-language models with 3D perception APIs and executable code. Existing RUAs, however, treat RGB-D back-projections and execution feedback as exact point estimates. Under realistic depth calibration drift, sensor noise, or mask dropouts, even online-RL-trained models suffer steep drops in success rate and fall into repetitive empty-grasp loops. We introduce \textbf{Bayesian-RUA}, a posterior-guided, model-agnostic epistemic control layer that operates without simulator ground truth or episode resets. In \textbf{Phase~1} (zero training), a Bayesian controller runs four unified primitives through a thin harness adapter: Step-0 1D mixture depth calibration, five-mode discrete failure tracking, failure-gated Bayesian Experimental Design for active wrist verification, and local GP-UCB grasp search with M-open escalation. In \textbf{Phase~2} (optional post-training), we expose compact \texttt{[BayesState]} telemetry and adapt open-weight backbones with KL-anchored Bayesian Advantage-Weighted Regression (B-AWR). Across \textbf{1,992 paired simulation episodes} spanning Fast-RUA (4B, 9B, 27B-RL) on LIBERO-PRO and RoboCasa~365 plus zero-training transfer to PyRUA-Lean, Bayesian-RUA raises 27B-RL Hard-Drift success from 45.8\% to 79.2\% ($+33.3$\,pp, $p=0.0215$) with zero clean regression, enables 4B Phase~2 distillation to match 6.75$\times$ larger 27B-RL on clean tasks (70.8\%) while outperforming it by $+11.1$\,pp on degraded RGB-D, and boosts PyRUA-Lean 3D pick-and-place by $+20.4$\,pp ($p=0.0347$). Code is available at \url{https://github.com/DataArcTech/Bayesian-RUA}.

\end{abstract}

\section{Introduction}
\label{sec:intro}

Robot-Use Agents (RUAs) have emerged as a strong alternative to monolithic end-to-end Vision-Language-Action (VLA) policies for generalizable robotic manipulation. Rather than mapping raw images directly to low-level joint torques, systems such as Fast-RUA~\citep{guo2026fastrua}, PyRUA-Lean~\citep{si2026pyrualean}, PyRUA-Coder~1.0~\citep{si2026pyruacoder}, OpenRUA~\citep{chu2026openrua}, and PEAR~\citep{tang2026pear} expose calibrated camera observations, 3D perception APIs, and motion primitives to a vision-language model (VLM) inside an interactive Python or tool-calling loop. By offloading spatial arithmetic to executable code and 3D harnesses, RUAs achieve strong semantic reasoning and zero-shot layout generalization across embodiments without collecting teleoperated demonstrations for every scene.

\begin{figure*}[t]
  \centering
  \includegraphics[width=\textwidth]{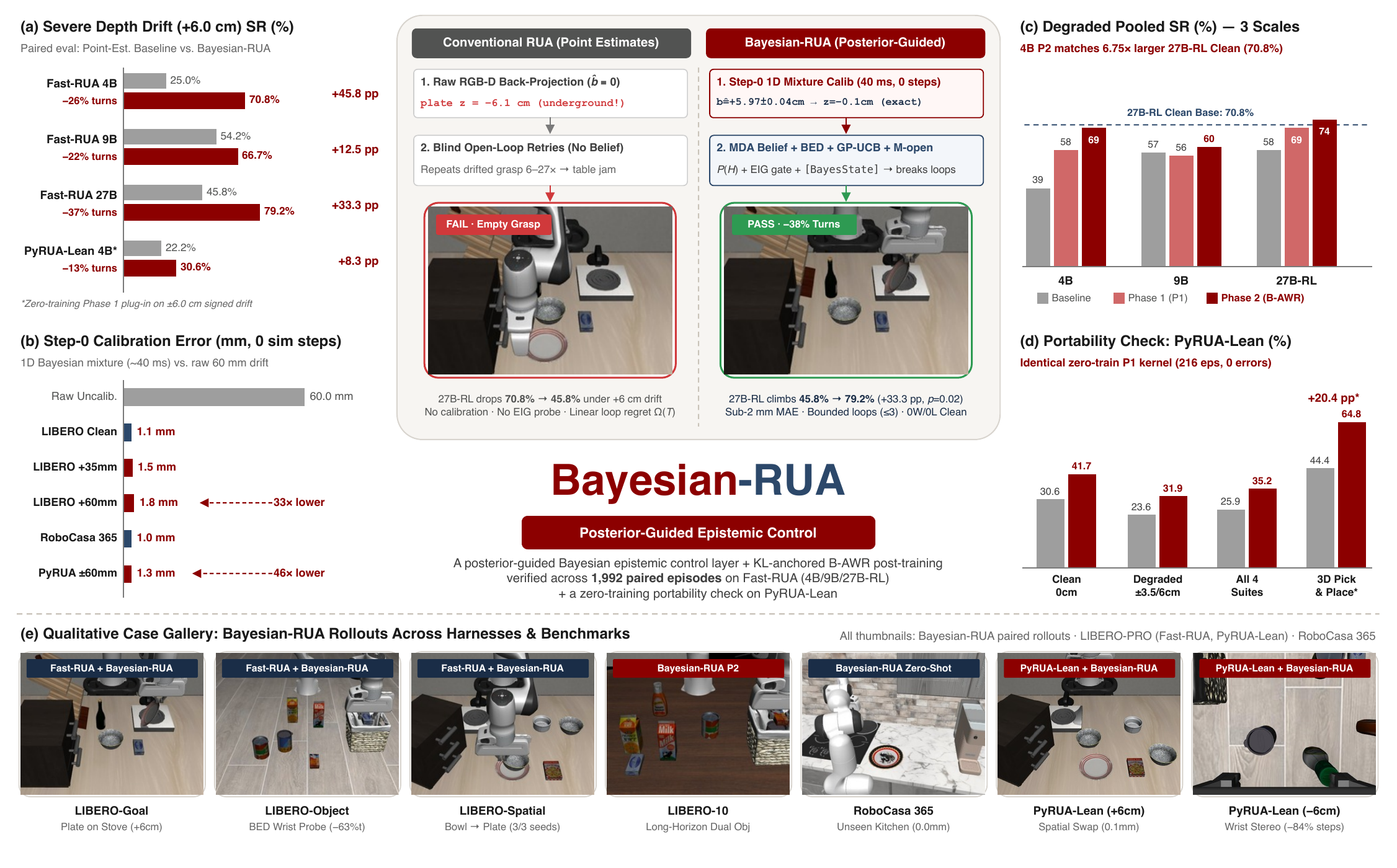}
  \caption{\textbf{Overview of Bayesian-RUA.} Conventional RUAs treat 3D perception outputs as exact point estimates ($\hat{b}\equiv 0$), causing empty-grasp loops under optical-axis depth drift (center left). \textbf{Bayesian-RUA} attaches a posterior-guided epistemic control layer (Step-0 1D mixture calibration, MDA belief tracking, failure-gated BED probing, GP-UCB grasp optimization, and M-open escalation) plus optional KL-anchored B-AWR post-training (center right). Across 1,992 paired episodes on Fast-RUA (4B/9B/27B-RL) and PyRUA-Lean, Bayesian-RUA delivers (a)~large Hard-Drift gains with 13--37\% fewer turns, (b)~sub-2\,mm zero-step calibration, (c)~degraded RGB-D gains across model scales, (d)~zero-training transfer to PyRUA-Lean, and (e)~consistent execution across LIBERO-PRO and unseen RoboCasa~365 kitchens.}
  \label{fig:teaser}
\end{figure*}

Existing RUA frameworks treat 3D perception outputs (such as \texttt{robot.measure}, \texttt{robo.segment}, and depth back-projections) and physical execution outcomes as exact \emph{point estimates}. Whenever sensors deviate from ideal simulation, this assumption triggers three concrete failure modes. First, systematic RGB-D optical-axis depth drift ($+3.5$\,cm to $\pm 6.0$\,cm) shifts reconstructed object heights into or above the table surface; even an online-GRPO flagship model such as Fast-RUA-27B-RL drops from 70.8\% clean success to 45.8\% under $+6.0$\,cm drift, looping on empty grasps or table collisions. Second, multi-statement code cells cut token latency~\citep{si2026pyruacoder} but omit mid-episode uncertainty verification, leaving the planner acting on stale coordinates after occlusion or segmentation dropout. Third, when grasps miss or motions stall, heuristic retries maintain no posterior over failure causes and cannot weigh the information gain of active re-observation against tight episode step budgets.

We address these failures with \textbf{Bayesian-RUA}, a posterior-guided, model-agnostic epistemic control layer that equips an RUA planner with an explicit in-episode belief over physical latent states. Because it sits at the perception--action boundary through a thin adapter, Bayesian-RUA adds zero-step physical calibration, uncertainty-guided verification, and bounded loop recovery to an RUA without simulator ground truth or episode resets. Conceptually, Bayesian-RUA extends our predecessor \textbf{Bayesian-Agent}~\citep{wu2026bayesianagent} from discrete cross-task skill reliability in digital environments to an in-episode, continuous--discrete Belief-POMDP~\citep{kaelbling1998pomdp} in physical manipulation, replacing conjugate skill counts with Model Discovery Agent (MDA) belief tracking, Bayesian Experimental Design (BED), and local Bayesian optimization.

Figure~\ref{fig:teaser} summarizes our two-phase design and empirical findings. In \textbf{Phase~1} (zero training, frozen backbone), Bayesian-RUA runs four primitives at the harness boundary: (1)~a Step-0 1D inlier--outlier mixture depth calibrator that fuses multi-view geometric consistency in $\approx$40\,ms with zero simulation steps, reaching 0.7--2.0\,mm mean absolute error (MAE); (2)~an MDA discrete filter tracking five physical failure hypotheses (\texttt{nominal}, \texttt{depth\_bias}, \texttt{occlusion}, \texttt{grasp\_offset}, \texttt{kinematic\_block}); (3)~a failure-gated BED intervention selector that trades expected task gain and conditional mutual information against action cost; and (4)~an RBF GP-UCB grasp-offset optimizer paired with M-open Posterior Predictive Check (PPC) escalation to bound retry loops. In \textbf{Phase~2} (optional post-training for open-weight backbones), we append a one-line \texttt{[BayesState]} summary to tool feedback and train LoRA policies via KL-anchored Bayesian Advantage-Weighted Regression (B-AWR) on disjoint training seeds, combining exact reverse-KL anchoring via LoRA adapter toggling with a bounded hinge penalty on repeated failure loops.

Our theoretical analysis decomposes an RUA's suboptimality gap into calibration error, epistemic diagnostic regret, and belief--policy mismatch, showing how Phase~1 suppresses the first two terms and Phase~2 reduces the third while bounding clean degradation via reverse KL. Empirically, we run \textbf{1,992 paired simulation episodes} on Fast-RUA across three model scales (4B, 9B, 27B-RL) and two benchmarks (LIBERO-PRO and RoboCasa~365), together with zero-training transfer to a second harness, PyRUA-Lean. Our experiments also reveal two scaling regularities: a \emph{model-capacity $\times$ active-probe} trade-off showing why failure-gating prevents clean regression on strong backbones, and a \emph{KL-anchored posterior internalization} effect through which 4B Phase~2 distillation matches 6.75$\times$ larger 27B-RL on clean tasks while Phase~2 lifts 27B-RL to 79.2\% under $+6.0$\,cm drift.

Our contributions are four-fold:
\begin{itemize}
  \item \textbf{Posterior-guided Bayesian epistemic control for RUAs.} We formulate in-episode RUA control as a composite Belief-POMDP and instantiate Phase~1 with zero-step mixture depth calibration, five-mode MDA tracking, failure-gated BED probing, GP-UCB grasp search, and M-open PPC escalation, backed by formal concentration, regret, and anti-loop guarantees.
  \item \textbf{Capacity--probing analysis and Phase~2 KL-anchored B-AWR.} We characterize why speculative probing hurts strong backbones whereas failure-gating preserves clean performance on 9B and unlocks degraded-regime recovery on 27B-RL. We then introduce Phase~2 B-AWR with native \texttt{[BayesState]} telemetry, LoRA-toggled reverse-KL anchoring, and bounded hinge loop contrast, proving clean non-degradation and anti-collapse convergence.
  \item \textbf{Paired multi-scale and cross-benchmark evaluation.} Across 1,776 paired Fast-RUA episodes (4B, 9B, 27B-RL) on LIBERO-PRO and unseen RoboCasa~365 kitchens with isolated train/test seeds, Bayesian-RUA raises 27B-RL Hard-Drift success by $+33.3$\,pp ($p=0.0215$) with 0W/0L clean parity, lifts 4B Hard-Drift by $+45.8$\,pp ($p=0.0010$), enables 4B Phase~2 distillation to match 27B-RL clean accuracy, and achieves 0.7--1.3\,mm zero-shot calibration MAE on RoboCasa~365.
  \item \textbf{Plug-and-play cross-harness transfer.} Because the epistemic controller operates at standard perception and action boundaries, the identical zero-training Phase~1 core transfers to \texttt{PyRUA-Lean} through a thin adapter, yielding $+20.4$\,pp on 3D pick-and-place across 216 episodes ($p=0.0347$).
\end{itemize}

\section{Related Work}
\label{sec:related}

\paragraph{Robot-Use Agents and Embodied Harnesses.}
End-to-end visuomotor policies such as OpenVLA~\citep{kim2024openvla}, $\pi_0$~\citep{black2025pi0}, $\pi_{0.5}$~\citep{physicalintelligence2025pi05}, GR00T~N1~\citep{nvidia2025groot}, and world action models~\citep{ye2026dreamzero} execute at high control frequencies, yet rely heavily on embodiment-specific demonstrations and degrade sharply under counterfactual spatial or object swaps~\citep{zhou2025liberopro,fei2026liberoplus}. Building on program synthesis for robotics~\citep{liang2023code,huang2023voxposer} and executable code agents~\citep{wang2024codeact}, recent Robot-Use Agents drive manipulators directly through interactive code, tool, or terminal harnesses: CaP-X~\citep{fu2026capx}, ASPIRE~\citep{lu2026aspire}, VLCP~\citep{naouali2026vlcp}, Harness~VLA~\citep{zhang2026harnessvla}, RobotUse~\citep{lee2026robotuse}, uni-robot-agent~\citep{yuan2026unirobotagent}, and JustRUA~\citep{wang2026justrua} demonstrate strong zero-shot generalization using frontier VLMs~\citep{openai2026gpt6astra,yang2026astranomy,zhang2026unexpected}. On the Pareto frontier of accuracy, API cost, latency, and robustness, cloud-backed agents such as PyRUA-Lean~\citep{si2026pyrualean} (94.0\% clean LIBERO-PRO at \$0.79/episode with GPT-6 Astra) and OpenRUA~\citep{chu2026openrua} (69.0\% LIBERO-10 at \$10.0/episode) incur steep API costs and multi-second turn latency, while local post-trained agents—PEAR~\citep{tang2026pear} ($\approx$50k H100-hours, 4.3\,s/action), Fast-RUA~\citep{guo2026fastrua} (persistent 3D tool harness, sub-second local latency), and PyRUA-Coder~1.0~\citep{si2026pyruacoder} (residual contextual reasoning in Python cells)—dramatically reduce compute and latency. Alongside dexterous and real-world extensions~\citep{ruan2026pyruadex,wang2026pyruareal}, all of these harnesses assume calibrated, point-estimate 3D perception and rely on uncalibrated heuristic retries upon failure. Bayesian-RUA is orthogonal to this entire design space: it wraps any RUA perception--action boundary to add principled physical calibration and epistemic failure recovery.

\paragraph{Uncertainty Modeling and Bayesian Agents.}
Classical robotics formulates active perception and physical uncertainty through Belief-POMDPs~\citep{kaelbling1998pomdp}, Bayesian Experimental Design (BED)~\citep{chaloner1995bed}, robust M-estimation~\citep{huber1981robust}, Gaussian Process Upper Confidence Bound (GP-UCB) bandit optimization~\citep{srinivas2010gpucb}, and M-open model criticism via Posterior Predictive Checks (PPC)~\citep{gelman1996ppc,bernardo2000bayesian}. In the LLM agent community, iterative self-correction loops such as ReAct~\citep{react} and Reflexion~\citep{reflexion} rely on verbal feedback without calibrated probabilities. More recently, BayesAgent~\citep{bayesagent2026} introduced verbalized probabilistic graphical modeling for text reasoning, while our prior work \textbf{Bayesian-Agent}~\citep{wu2026bayesianagent} established posterior-guided skill evolution across digital LLM agent harnesses using Beta-categorical shrinkage over discrete cross-task trajectories. Bayesian-RUA extends this lineage into embodied physical worlds: instead of discrete skill reliability across tasks, we infer coupled continuous 3D depth bias, discrete physical failure modes, and local 3D grasp-offset reward surfaces within a single manipulation episode.

\paragraph{Post-Training for Embodied and Tool-Use Agents.}
Recent post-training for open-weight RUAs combines supervised fine-tuning (SFT) on distilled trajectories with online simulation RL such as GRPO~\citep{shao2024deepseekmath}, as in PEAR~\citep{tang2026pear}, CaPtain~\citep{fan2026captain}, AgenticRoboRL~\citep{liu2026agenticroborl}, Fast-RUA~\citep{guo2026fastrua}, and PyRUA-Coder~\citep{si2026pyruacoder}. Comparative studies show that aggressive multi-epoch SFT risks memorizing narrow trajectories and eroding pretrained generalization, whereas KL-constrained updates preserve base capabilities~\citep{chu2025sft,shenfeld2026rlsrazor}. Offline Advantage-Weighted Regression (AWR)~\citep{peng2019awr} and ReST-EM~\citep{singh2024restem} offer stable, sample-efficient alternatives when online RL rollouts are expensive. Our Phase~2 B-AWR adapts AWR to belief-conditioned multimodal code policies by coupling group-relative advantage weighting with exact reverse-KL anchoring via zero-overhead LoRA adapter toggling~\citep{hu2022lora} and a bounded hinge margin penalty on repeated loop failures.

\section{Methodology}
\label{sec:method}

\begin{figure*}[t]
  \centering
  \includegraphics[width=\textwidth]{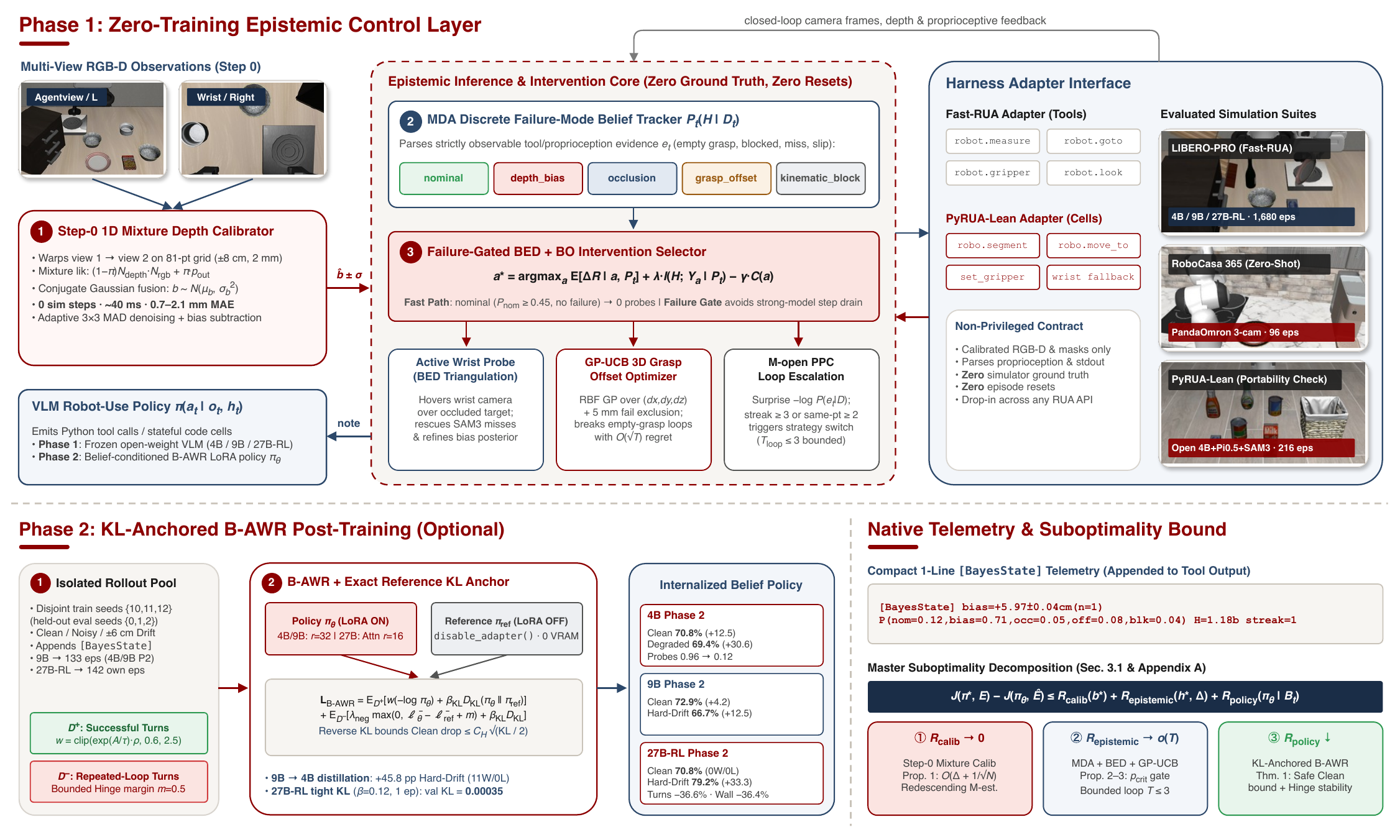}
  \caption{\textbf{Bayesian-RUA Architecture.} \textbf{Top (Phase~1):} Multi-view RGB-D frames feed a zero-step 1D inlier--outlier mixture depth calibrator ($\approx$40\,ms), while an MDA filter tracks five physical failure hypotheses and selects interventions via failure-gated BED + BO (active wrist verification, GP-UCB grasp-offset optimization, or M-open PPC escalation) through a thin harness adapter (Fast-RUA, PyRUA-Lean). \textbf{Bottom Left (Phase~2):} Strictly isolated rollout seeds train LoRA policies with group-relative B-AWR, zero-VRAM LoRA-toggled exact reverse KL, and bounded hinge loop contrast. \textbf{Bottom Right:} Compact one-line \texttt{[BayesState]} telemetry and our three-term suboptimality decomposition linking each module to formal guarantees.}
  \label{fig:method}
\end{figure*}

Bayesian-RUA inserts a posterior-guided epistemic control layer between a Vision-Language Model (VLM) planner and the perception--action boundary of a Robot-Use Agent (RUA). Figure~\ref{fig:method} illustrates the two phases: \textbf{Phase~1} runs with zero training through a thin harness adapter; \textbf{Phase~2} optionally internalizes compact \texttt{[BayesState]} belief telemetry into open-weight policy parameters via KL-anchored Bayesian Advantage-Weighted Regression (B-AWR).

\subsection{Problem Formulation and Suboptimality Decomposition}
\label{sec:formulation}

We model single-episode manipulation under imperfect RGB-D sensing and execution feedback as a composite Belief-POMDP~\citep{kaelbling1998pomdp} parameterized by an unknown physical latent state
\begin{equation}
  z = (b^\star,\; h^\star,\; f^\star),
  \label{eq:latent_state}
\end{equation}
where $b^\star \in [-B, B]$ is the systematic optical-axis RGB-D depth bias (meters), $h^\star \in \mathcal{H} = \{\text{nom}, \text{bias}, \text{occ}, \text{off}, \text{blk}\}$ is the active physical failure mode for the current subgoal (nominal, depth bias, occlusion/dropout, grasp offset, or kinematic/contact block), and $f^\star(\delta)$ is the local grasp success surface over 3D offsets $\delta = (\Delta x, \Delta y, \Delta z) \in \Delta \subset \mathbb{R}^3$. At turn $t$, the agent maintains a factored epistemic belief $\mathcal{B}_t = (p_t(b), P_t(H), \mathcal{GP}_t(f))$ strictly from observable multi-view camera frames, calibrated camera intrinsics/extrinsics, and tool/proprioceptive feedback.

Let $J(\pi, \mathcal{E})$ denote expected episode return under policy $\pi$ in environment $\mathcal{E}(z)$, and let $\pi^\star(\cdot \mid o, \mathcal{B}_t^\star)$ be the optimal belief-conditioned policy under exact physical calibration. For any deployed RUA policy $\pi_\theta$ interacting through estimated geometry $\hat{\mathcal{E}}$, the total suboptimality gap decomposes into three interpretable terms (formal derivation in Appendix~\ref{app:master_decomp}):
\begin{equation}
\begin{aligned}
  &J(\pi^\star, \mathcal{E}) - J(\pi_\theta, \hat{\mathcal{E}}) \;\le\; \underbrace{\mathcal{R}_{\text{calib}}(b^\star)}_{\text{calibration error}} \\
  &\quad + \underbrace{\mathcal{R}_{\text{epistemic}}(h^\star, \Delta)}_{\text{diagnostic \& loop}} + \underbrace{\mathcal{R}_{\text{policy}}(\pi_\theta \mid \mathcal{B}_t)}_{\text{belief--policy gap}}.
\end{aligned}
\label{eq:master_decomp}
\end{equation}
Conventional point-estimate RUAs implicitly assume $\hat{b} \equiv 0$ and $P_t(\text{nom}) \equiv 1$, leaving $\mathcal{R}_{\text{calib}} = \Omega(|b^\star|)$ as an irreducible geometric error floor and inducing $\mathcal{R}_{\text{epistemic}} = \Omega(T)$ linear regret from repeated empty-grasp loops. Phase~1 drives $\mathcal{R}_{\text{calib}} \to 0$ and $\mathcal{R}_{\text{epistemic}} \to o(T)$ with a frozen policy $\pi_{\text{ref}}$, while Phase~2 safely shrinks $\mathcal{R}_{\text{policy}}$ by conditioning $\pi_\theta$ directly on $\mathcal{B}_t$.

\paragraph{Harness interface.}
Phase~1 interacts with any RUA solely through a thin harness adapter exposing calibrated camera views, RGB-D back-projection hooks, and text/proprioceptive execution summaries. On Fast-RUA and PyRUA-Lean this adapter wraps existing perception and motion primitives without modifying the planner or simulator (Appendix~\ref{app:harness_adapter}).

\subsection{Step-0 1D Bayesian Mixture Depth Calibration}
\label{sec:step0_calib}

\paragraph{Motivation.}
Systematic RGB-D depth drift corrupts every downstream 3D back-projection before the robot moves a single millimeter. Waiting for physical grasp failures to diagnose depth bias wastes precious turns and risks table collisions.

\paragraph{Design.}
At Step~0—before Turn~1 executes and consuming \emph{zero simulation steps}—Bayesian-RUA automatically selects an available wide-parallax calibrated camera pair $(v_1, v_2)$ (e.g., \texttt{wrist}$\leftrightarrow$\texttt{agentview} on tabletop manipulators or \texttt{left}$\leftrightarrow$\texttt{right} on mobile kitchen platforms). After $5\times 5$ median depth denoising and Gaussian RGB smoothing, we sample $N \le 1000$ non-robot foreground pixels $\{x_i\}_{i=1}^N$ from $v_1$ and evaluate a discretized 81-point bias grid $b \in [-8, +8]$\,cm ($\Delta_{\text{grid}} = 2$\,mm) with Gaussian prior $p_0(b) = \mathcal{N}(0, 0.05^2)$. For each candidate bias $b$, pixel $x_i$ with raw depth $d_{1,i}^{\text{raw}}$ back-projects along ray $\mathbf{r}_{1,i}$ to 3D point $\mathbf{X}_i(b) = \mathbf{o}_1 + (d_{1,i}^{\text{raw}} - b)\mathbf{r}_{1,i}$ and reprojects into view $v_2$ at pixel $(u_{2,i}, v_{2,i})$ with predicted depth $z_{2,i}(b)$. To tolerate occlusions, background discontinuities, and robot-arm pixels, we evaluate a robust inlier--outlier mixture log-posterior:
\begin{equation}
\begin{aligned}
  &\log p(b \mid v_1, v_2) = \log p_0(b) + \alpha_N \sum_{i=1}^{N} \log\Big[\pi_{\text{out}} \\
  &\quad + (1{-}\pi_{\text{out}})\exp\!\Big(-\tfrac{e_{d,i}^2(b)}{2\sigma_d^2} - \tfrac{\|\mathbf{e}_{c,i}(b)\|_2^2}{2\sigma_c^2}\Big)\Big],
\end{aligned}
\label{eq:mixture_calib}
\end{equation}
where $e_{d,i}(b) = (d_{2}^{\text{raw}}(u_{2,i},v_{2,i}) - b) - z_{2,i}(b)$ is cross-view depth discrepancy ($\sigma_d=8$\,mm), $\mathbf{e}_{c,i}(b)$ is RGB photometric residual ($\sigma_c=0.08$), $\pi_{\text{out}}=0.03$ is the uniform outlier floor, and $\alpha_N = \min(1, 150/N)$ prevents overconfident variance collapse from correlated pixels. The resulting posterior mean $\mu_b$ and variance $\sigma_b^2$ (valid when peak inlier fraction $\ge 0.025$ and $\sigma_b \le 1.5$\,cm) fuse via exact conjugate Gaussian precision weighting into per-camera and shared posteriors $b \sim \mathcal{N}(\mu_{\text{post}}, \sigma_{\text{post}}^2)$, which are updated passively whenever new multi-view frames arrive. When local $3\times 3$ median absolute deviation (MAD) exceeds $2.5$\,mm, edge-preserving $3\times 3$ median filtering denoises depth maps before subtracting $\mu_{\text{post}}$ whenever $|\mu_{\text{post}}| \ge 1.2$\,cm and $|\mu_{\text{post}}|/\sigma_{\text{post}} \ge 2.0$.

\begin{proposition}[Step-0 Mixture Concentration and Outlier Robustness]
\label{prop:calib}
Under non-degenerate two-view parallax ($\angle(\mathbf{r}_1,\mathbf{r}_2) \ge \theta_{\min} > 0$) and positive true inlier fraction $\rho_{\mathrm{in}} > 0$, any erroneous bias hypothesis $|b - b^\star| > \epsilon$ incurs a strictly positive expected KL divergence lower bound proportional to $\rho_{\mathrm{in}} \sin^2\theta_{\min}\,(b - b^\star)^2$, yielding exponential posterior concentration and mean error $\mathcal{O}(\Delta_{\mathrm{grid}} + N_{\mathrm{eff}}^{-1/2})$. Moreover, the outlier floor $\pi_{\mathrm{out}} > 0$ induces a redescending M-estimator influence function $\psi(e) \to 0$ as $|e|\to\infty$, bounding occlusion and segmentation-leakage bias (proof in Appendix~\ref{app:prop1}).
\end{proposition}

\subsection{MDA Belief Tracking and Failure-Gated BED}
\label{sec:mda_bed}

\paragraph{Motivation.}
Calibration alone cannot fix segmentation dropouts, partial occlusions, or narrow-rim grasp failures that occur mid-episode. Conversely, uncalibrated heuristic retries waste turns, while indiscriminate active wrist probing can exhaust step budgets on strong backbones.

\paragraph{Design.}
After each executed tool call or Python cell, Bayesian-RUA parses strictly observable execution evidence $e_t$ (segmentation misses, single-view warnings, empty gripper closures, object slips, blocked motions, and repeated failures within $3$\,cm) and updates a discrete posterior over the five physical hypotheses $\mathcal{H}$ via transition-mixed Bayes filtering:
\begin{equation}
\begin{aligned}
  \tilde{P}_{t-1} &= (1-\eta) P_{t-1} + \eta P_0, \\
  P_t(h) &\propto \tilde{P}_{t-1}(h)\,P(e_t \mid h),
\end{aligned}
  \label{eq:mda_update}
\end{equation}
with default prior $P_0 = [0.70, 0.08, 0.08, 0.08, 0.06]$ and subgoal mixing rate $\eta = 0.18$ so beliefs never lock permanently across multi-object subgoals. When nominal health holds ($P_t(\text{nom}) \ge 0.45$ and no failure occurred), the controller takes a zero-overhead \emph{fast path}. Otherwise, it evaluates five interventions—\texttt{continue}, \texttt{active\_probe}, \texttt{offset\_probe}, \texttt{kinematic\_escape}, and \texttt{m\_open\_replan}—using a unified BO + BED utility:
\begin{equation}
\begin{aligned}
  U(a \mid P_t) &= \mathbb{E}_{P_t}[\Delta R \mid a] \\
  &\quad + \lambda\, I(H; Y_a \mid P_t) - \gamma\, C(a),
\end{aligned}
  \label{eq:bed_utility}
\end{equation}
where $I(H; Y_a \mid P_t) = H(\sum_k P_t(h_k) P(Y_a|h_k)) - \sum_k P_t(h_k) H(P(Y_a|h_k))$ is exact conditional mutual information in bits, $\lambda = 0.65$, and $\gamma = 0.55$ penalizes step/latency cost $C(a)$. The \texttt{active\_probe} action (hovering the wrist camera over the target for close-up RGB re-detection and high-parallax re-calibration) is \textbf{failure-gated}: it unlocks only after a physical grasp/slip failure or complete detection blackout, provided remaining step budget exceeds 140 steps and the gripper is empty.

\begin{proposition}[MDA Identification, BED Termination, and Capacity Scaling Law]
\label{prop:mda_bed}
(i)~If the evidence likelihood matrix separates the true fault $h^\star$ with minimum KL gap $\kappa > 0$, incorrect hypotheses decay at rate $\mathcal{O}(e^{-\kappa t})$ within a fixed subgoal while mixing $\eta$ maintains bounded tracking lag $\mathcal{O}(\eta/\kappa)$ across subgoal switches. (ii)~Since $I(H; Y_a \mid P_t) \le H(P_t)$ vanishes as $P_t$ concentrates, active probing terminates in finitely many steps once $H(P_t) < \gamma C(a)/\lambda$. (iii)~For a backbone with clean single-try success rate $p_{\mathrm{base}}$, unconditional probing yields net gain $\Delta U(p_{\mathrm{base}}) > 0$ iff $p_{\mathrm{base}} < p_{\mathrm{crit}}$; gating probes on observed failures eliminates negative clean expected utility for high-capacity backbones ($p_{\mathrm{base}} > p_{\mathrm{crit}}$) while preserving degraded-regime information gain (proof in Appendix~\ref{app:prop2}).
\end{proposition}

\subsection{Local GP-UCB Grasp Optimization and M-open PPC Escalation}
\label{sec:gpucb_mopen}

When \texttt{offset\_probe} is selected after an empty or slipped grasp around target center $\mathbf{c}$, a lightweight RBF Gaussian Process over a 99-point 3D offset grid $\Delta \subset [-2, 2]\times[-2, 2]\times[-1.5, 1.0]$\,cm (lengthscale $\ell=1.8$\,cm, $\sigma_n^2=0.04$, $\beta=2.0$, prior mean $\mu_0(\delta) = -2\|\delta\|_2$ with downward-$z$ boost after empty closure) selects the next grasp offset by maximizing UCB while enforcing a $5$\,mm exclusion radius around previously failed offsets. Simultaneously, Bayesian-RUA monitors Posterior Predictive Check (PPC) surprise $-\log \sum_h \tilde{P}_{t-1}(h) P(e_t \mid h)$ and escalates to \texttt{m\_open\_replan} whenever consecutive failures reach $\ge 3$ or repeated same-target failures reach $\ge 2$, instructing the planner to abandon the failing approach direction or switch to pixel-level re-localization.

\begin{proposition}[Sublinear Grasp Regret and Bounded Anti-Loop Termination]
\label{prop:gpucb}
For any smooth local grasp reward surface $f^\star$ in the RBF RKHS over finite grid $\Delta \subset \mathbb{R}^3$, GP-UCB achieves cumulative regret $R_T = \mathcal{O}(\sqrt{T \beta_T (\log T)^4}) = o(T)$~\citep{srinivas2010gpucb}, strictly improving over the $\Omega(T)$ linear regret of repeated point-estimate retries. Combined with the $5$\,mm exclusion radius and M-open PPC trigger, any unproductive retry loop is deterministically bounded by $T_{\mathrm{loop}} \le 3$ turns (proof in Appendix~\ref{app:prop3}).
\end{proposition}

\begin{algorithm}[t]
\caption{Bayesian-RUA Phase~1 Epistemic Control Loop}
\label{alg:phase1}
\small
\begin{algorithmic}[1]
\Require RUA adapter $\mathcal{A}$, frozen or Phase-2 policy $\pi$, failure-gate flag $g_{\text{fail}}$, telemetry flag $g_{\text{state}}$
\State \textbf{Step 0 (0 sim steps):} Fetch calibrated multi-view frames $(v_1, v_2)$ via $\mathcal{A}$; run 81-pt mixture calibration Eq.~\eqref{eq:mixture_calib} to initialize $b \sim \mathcal{N}(\mu_{\text{post}}, \sigma_{\text{post}}^2)$ and $P_0(H)$
\For{turn $t = 1, \dots, T_{\max}$ until episode terminates}
  \State Policy $\pi$ generates tool/code action $a_t$; $\mathcal{A}$ applies adaptive MAD denoising \& bias correction $-\mu_{\text{post}}$ to all RGB-D back-projections
  \State Parse observable feedback $e_t$ from execution trace; passively fuse new multi-view frames if available
  \State Update $P_t(H)$ via Eq.~\eqref{eq:mda_update}; update GP-UCB on grasp failure
  \If{$P_t(\text{nom}) \ge 0.45$ and no failure in $e_t$}
    \State $n_t \gets \varnothing$ \Comment{Zero-overhead nominal fast path}
  \Else
    \State Check failure gate $g_{\text{fail}}$ and M-open PPC trigger
    \State Select $a^\star = \arg\max_a U(a \mid P_t)$ via Eq.~\eqref{eq:bed_utility}
    \State Execute active wrist probe / suggest GP-UCB offset / emit M-open replan note $n_t$
  \EndIf
  \State Append \texttt{[BayesState]} (if $g_{\text{state}}$) and $n_t$ to tool output
\EndFor
\end{algorithmic}
\end{algorithm}

\subsection{Phase~2: KL-Anchored B-AWR Post-Training}
\label{sec:phase2_bawr}

\paragraph{Native Belief Conditioning.}
While Phase~1 removes geometric bias and breaks failure loops around a frozen policy $\pi_{\text{ref}}$, an untrained backbone has never seen epistemic uncertainty states and reacts only after failures occur. For open-weight RUAs, Phase~2 appends a single structured telemetry line to every tool response:
\begin{tcolorbox}[colback=bgcolor,colframe=navyaccent!45,boxrule=0.6pt,arc=2pt,left=4pt,right=4pt,top=3pt,bottom=3pt]
\scriptsize\ttfamily
[BayesState] bias=+5.97$\pm$0.04cm(n=1) P(nom=0.12,bias=0.71, occ=0.05,off=0.08,blk=0.04) H=1.18b fail\_streak=1
\end{tcolorbox}
We collect Phase~1 rollouts on \emph{disjoint training seeds} ($\{10,11,12\}$, never overlapping evaluation seeds $\{0,1,2\}$) across Clean, Noisy, and $\pm 6.0$\,cm Drift regimes. Each episode receives an efficiency-shaped reward $r = \mathbb{I}[\text{succ}](1 + 0.35(1 - \text{steps}/\text{limit})) - 0.12\min(n_{\text{empty}}, 5)$, standardized into group-relative advantages $A(s,a) = (r - \mu_{g})/(\sigma_{g} + 0.05)$ per $(\text{task}, \text{regime})$ group~\citep{shao2024deepseekmath}. Positive turns $\mathcal{D}^+$ from successful episodes receive clipped exponential AWR weights $w(s,a) = \mathrm{clip}(\exp(A/\tau)\cdot\rho_{\text{reg}}, 0.6, 2.5)$ ($\tau=1.0$, $\rho_{\text{reg}}=1.25$ on degraded regimes), while up to two repeated-failure loop turns per failed episode form a capped negative set $\mathcal{D}^-$ ($\le 12\%$). Applying LoRA~\citep{hu2022lora} to $\pi_{\text{ref}}$, we compute exact reference log-probabilities via \texttt{disable\_adapter()} with no extra GPU memory and minimize:
\begin{equation}
\begin{aligned}
  &\mathcal{L}_{\text{B-AWR}}(\theta)
  = \mathbb{E}_{\mathcal{D}^+}\!\big[w(s,a)(-\log\pi_\theta(a|s))\big] \\
  &\; + \mathbb{E}_{\mathcal{D}^-}\!\big[\lambda_{\text{neg}}\max(0,\bar{\ell}_\theta - \bar{\ell}_{\text{ref}} + m)\big] \\
  &\; + \beta_{\text{KL}}\,\mathbb{E}_{\mathcal{D}^+\cup\mathcal{D}^-}\!\big[D_{\text{KL}}(\pi_\theta(\cdot|s)\,\|\,\pi_{\text{ref}}(\cdot|s))\big],
\end{aligned}
\label{eq:bawr_loss}
\end{equation}
where $\bar{\ell}_\theta = \frac{1}{|a^-|}\sum_j \log \pi_\theta(a^-_j \mid s^-, a^-_{<j})$ is the mean supervised token log-probability of a loop turn, $\lambda_{\text{neg}}=0.15$, and $m=0.5$. The KL regularizer evaluates exact reverse KL $D_{\text{KL}}(\pi_\theta \| \pi_{\text{ref}})$ directly on supervised action tokens.

\begin{theorem}[B-AWR Variational Optimality, Safe Clean Non-Degradation, and Anti-Collapse Convergence]
\label{thm:bawr}
Under bounded advantage weights $w \in [w_{\min}, w_{\max}]$ and $L$-smooth LoRA parameterization: (i)~the nonparametric KL-regularized policy improvement objective admits the unique exponentially tilted optimum $\pi^\star(a|s) \propto \pi_{\mathrm{ref}}(a|s)\exp(A(s,a)/\tau)$, and Eq.~\eqref{eq:bawr_loss} balances mode-covering forward projection on $\mathcal{D}^+$ with mode-seeking reverse-KL trust-region anchoring; (ii)~by the Performance Difference Lemma~\citep{kakade2002approximately} and Pinsker's inequality, any clean performance degradation is strictly upper-bounded by
\begin{equation}
\begin{aligned}
  J_{\mathrm{clean}}(\pi_{\mathrm{ref}}) &- J_{\mathrm{clean}}(\pi_\theta) \\
  &\le C_H \sqrt{\tfrac{1}{2}\,\mathbb{E}_{d^{\pi_{\mathrm{ref}}}_{\mathrm{clean}}}\!\big[D_{\mathrm{KL}}(\pi_\theta \,\|\, \pi_{\mathrm{ref}})\big]},
\end{aligned}
  \label{eq:clean_bound}
\end{equation}
with finite-sample PAC-Bayes generalization error scaling as $\mathcal{O}(\sqrt{(\mathrm{KL}+\log(1/\delta))/N_{\mathrm{ep}}})$; and (iii)~unlike unbounded negative likelihood, the lower-bounded ReLU hinge loss zeroes its gradient once $\bar{\ell}_\theta \le \bar{\ell}_{\mathrm{ref}} - m$, preventing autoregressive language collapse while guaranteeing $\mathcal{O}(1/\sqrt{K})$ convergence to a bounded-KL stationary point (proofs in Appendix~\ref{app:thm1}).
\end{theorem}

\section{Experiments}
\label{sec:exp}

We evaluate Bayesian-RUA across \textbf{1,992 paired simulation episodes} on Fast-RUA spanning three open-weight backbone scales (4B, 9B, 27B-RL) and two manipulation benchmarks (LIBERO-PRO and RoboCasa~365), together with zero-training transfer to PyRUA-Lean. Our experiments answer four questions: (1)~How much robustness and efficiency does Bayesian-RUA deliver across model scales from Phase~1 to Phase~2? (2)~How accurately does Step-0 mixture calibration generalize across camera geometries and signed biases, why is failure-gating necessary for strong backbones, and how does the controller transfer zero-shot to unseen RoboCasa~365 kitchens? (3)~Does the identical zero-training Phase~1 core transfer to a second RUA harness, \texttt{PyRUA-Lean}? (4)~What execution mechanisms explain the quantitative gains?

\subsection{Experimental Setup and Fairness Protocol}
\label{sec:exp_setup}

\paragraph{Strict Paired Perturbation Protocol.}
Every Baseline vs.\ Bayesian-RUA pair executes on the \emph{exact same} task, simulator seed, initial object pose, model checkpoint, and deterministically seeded sensor perturbation. Following physical RGB-D failure profiles, we evaluate three regimes: \textbf{Clean} ($0.0$\,cm depth bias, $0.0$\,cm noise, $0\%$ mask drop), \textbf{Noisy} ($+3.5$\,cm optical-axis bias, $0.8$\,cm Gaussian depth noise, $25\%$ external-camera SAM3 mask dropout), and \textbf{Hard-Drift} ($+6.0$\,cm bias, $1.0$\,cm noise, $30\%$ dropout). On PyRUA-Lean, we additionally evaluate \textbf{symmetric signed drift} ($\pm 3.5$\,cm and $\pm 6.0$\,cm, half positive and half negative) to test directional unbiasedness. Bayesian-RUA uses \emph{zero simulator ground-truth access} and \emph{zero episode resets}.

\paragraph{Benchmarks, Harnesses, and Baselines.}
(1)~\textbf{Fast-RUA on LIBERO-PRO}~\citep{guo2026fastrua,zhou2025liberopro}: We evaluate open-weight \texttt{Fast-RUA-4B-SFT}, \texttt{Fast-RUA-9B-SFT}, and online-RL \texttt{Fast-RUA-27B-RL} across four suites (\texttt{spatial\_swap}, \texttt{object\_swap}, \texttt{goal\_task}, \texttt{libero\_10\_task}) over 3 held-out evaluation seeds (\texttt{0, 1, 2}): 16 tasks (48 pairs) each in Clean and Noisy, and 8 tasks (24 pairs) in Hard-Drift, totaling 1,680 episodes across Phase~1, ablations, and Phase~2.
(2)~\textbf{Fast-RUA Zero-Shot on RoboCasa~365}~\citep{nasiriany2026robocasa365}: We evaluate \texttt{Fast-RUA-9B} (zero-skill mode) on 8 diverse unseen kitchen tasks (\texttt{pretrain50} test seeds \texttt{20, 21, 22}, 3-camera \texttt{PandaOmron} mobile manipulator) across Clean and Hard-Drift (96 episodes).
(3)~\textbf{Zero-Training Transfer on PyRUA-Lean (LIBERO-PRO)}~\citep{si2026pyrualean}: We attach the identical zero-training Phase~1 core to the official stateful Python-cell \texttt{PyRUA-Lean} harness running an unmodified open-weight stack (\texttt{PyRUA-Lean-Coder-v0.1-4B} + frozen \texttt{RLinf-Pi0.5} + \texttt{SAM3}) across all four \texttt{\_swap} suites (12 tasks $\times$ 3 seeds $\times$ 3 regimes = 108 pairs / 216 episodes, 0 runtime errors).

\paragraph{Phase~2 Training Isolation and Compute.}
All Phase~2 training trajectories are collected on disjoint seeds \texttt{\{10, 11, 12\}} (verified by an automated seed-leakage guard). For 4B and 9B Phase~2, we train LoRA ($r=32, \alpha=64$, all linear projections, 2 epochs, 66 steps, $\beta_{\text{KL}}\in\{0.05, 0.06\}$) on 133 successful 9B Phase~1 rollouts (999 positive + 28 negative-loop turns). For 27B-RL Phase~2, guided by Theorem~\ref{thm:bawr} to preserve online-GRPO generalization, we train Attention-only LoRA (\texttt{q,k,v,o}, $r=16, \alpha=32$, 1 epoch, 35 steps) with a tighter reverse-KL anchor ($\beta_{\text{KL}}=0.12$) on 142 own-policy 27B-RL Phase~1 rollouts (1,077 positive + 33 negative-loop turns). All runs execute on a cluster of $16\times 96$\,GB HBM AI accelerators (\texttt{bf16}). We report 3-seed mean$\pm$sample std success rate (SR), paired wins/losses (W/L), exact two-sided McNemar $p$-values, mean turns, wall-clock seconds, and Step-0 bias MAE. Because each evaluation seed contains 16 tasks (8 in Hard-Drift), a single-task flip shifts per-seed SR by 6.25--12.5\,pp; the $\pm$ therefore reflects finite cross-seed granularity over $n=3$ seeds, whereas all significance claims use exact paired McNemar tests on pooled pairs.

\begin{table*}[t]
\centering
\caption{\textbf{Three-Scale Paired Evaluation on LIBERO-PRO (Fast-RUA 4B, 9B, and 27B-RL; Held-Out Seeds \texttt{0, 1, 2}).} We compare Baseline Fast-RUA against zero-training Bayesian-RUA Phase~1 (\texttt{v3} on 4B; failure-gated \texttt{v3.1} on 9B/27B-RL) and Phase~2 KL-anchored B-AWR (trained strictly on disjoint seeds \texttt{10, 11, 12}). Bold marks the best SR per backbone and regime; $\pm$ is the sample std across the 3 evaluation seeds ($n=3$, each with 16 tasks or 8 in Hard-Drift); $p$ is exact two-sided McNemar test of Phase~2 vs.\ Baseline; Bias MAE is measured at Step~0 (0 simulation steps).}
\label{tab:main_progression}
\small
\setlength{\tabcolsep}{3.5pt}
\resizebox{\textwidth}{!}{%
\begin{tabular}{llccccccccr}
\toprule
\textbf{Model} & \textbf{Regime} & \textbf{Pairs} & \textbf{Base (\%)} & \textbf{Phase 1 (\%)} & \textbf{Phase 2 (\%)} & \textbf{$\Delta$P2 vs Base} & \textbf{W / L} & \textbf{McNemar $p$} & \textbf{Turns (B$\to$P2)} & \textbf{MAE (cm)} \\
\midrule
4B & Clean (0.0\,cm) & 48 & 58.3$\pm$7.2 & 58.3$\pm$3.6 & \gain{\bestmetric{70.8}$\pm$7.2} & \bestmetric{+12.5} & 7 / 1 & 0.0703 & 11.7$\to$10.8 & 0.10 \\
4B & Noisy (+3.5\,cm) & 48 & 45.8$\pm$9.6 & 54.2$\pm$9.6 & \gain{\bestmetric{68.8}$\pm$6.2} & \bestmetric{+22.9} & 13 / 2 & \bestmetric{0.0074} & 13.2$\to$10.3 & 0.15 \\
4B & Hard-Drift (+6.0\,cm) & 24 & 25.0$\pm$12.5 & 66.7$\pm$19.1 & \gain{\bestmetric{70.8}$\pm$7.2} & \bestmetric{+45.8} & 11 / 0 & \bestmetric{0.0010} & 14.5$\to$10.8 & 0.19 \\
4B & \textit{Degraded (Pooled)} & 72 & 38.9 & 58.3 & \gain{\bestmetric{69.4}} & \bestmetric{+30.6} & 24 / 2 & \bestmetric{$<$0.001} & 13.6$\to$10.5 & 0.16 \\
\midrule
9B & Clean (0.0\,cm) & 48 & 68.8$\pm$0.0 & 68.8$\pm$0.0 & \gain{\bestmetric{72.9}$\pm$3.6} & \bestmetric{+4.2} & 2 / 0 & 0.5000 & 10.1$\to$10.4 & 0.11 \\
9B & Noisy (+3.5\,cm) & 48 & \bestmetric{58.3}$\pm$3.6 & 52.1$\pm$7.2 & 56.2$\pm$6.2 & $-$2.1 & 5 / 6 & 1.0000 & 13.3$\to$11.1 & 0.15 \\
9B & Hard-Drift (+6.0\,cm) & 24 & 54.2$\pm$19.1 & 62.5$\pm$0.0 & \gain{\bestmetric{66.7}$\pm$7.2} & \bestmetric{+12.5} & 6 / 3 & 0.5078 & 13.4$\to$10.5 & 0.14 \\
9B & \textit{Degraded (Pooled)} & 72 & 56.9 & 55.6 & \gain{\bestmetric{59.7}} & \bestmetric{+2.8} & 11 / 9 & 0.8238 & 13.3$\to$10.9 & 0.14 \\
\midrule
27B-RL & Clean (0.0\,cm) & 48 & \bestmetric{70.8}$\pm$3.6 & 68.8$\pm$6.2 & \gain{\bestmetric{70.8}$\pm$3.6} & +0.0 & 0 / 0 & 1.0000 & 10.6$\to$10.7 & 0.13 \\
27B-RL & Noisy (+3.5\,cm) & 48 & 64.6$\pm$3.6 & 68.8$\pm$0.0 & \gain{\bestmetric{70.8}$\pm$7.2} & \bestmetric{+6.2} & 4 / 1 & 0.3750 & 13.2$\to$11.1 & 0.15 \\
27B-RL & Hard-Drift (+6.0\,cm) & 24 & 45.8$\pm$14.4 & 70.8$\pm$7.2 & \gain{\bestmetric{79.2}$\pm$7.2} & \bestmetric{+33.3} & 9 / 1 & \bestmetric{0.0215} & 16.4$\to$10.4 & 0.15 \\
27B-RL & \textit{Degraded (Pooled)} & 72 & 58.3 & 69.4 & \gain{\bestmetric{73.6}} & \bestmetric{+15.3} & 13 / 2 & \bestmetric{0.0074} & 14.2$\to$10.9 & 0.15 \\
\bottomrule
\end{tabular}%
}
\end{table*}

\subsection{Three-Scale Results and Phase~1 \texorpdfstring{$\to$}{to} Phase~2 Progression}
\label{sec:exp_main}

\begin{figure*}[t]
  \centering
  \includegraphics[width=\textwidth]{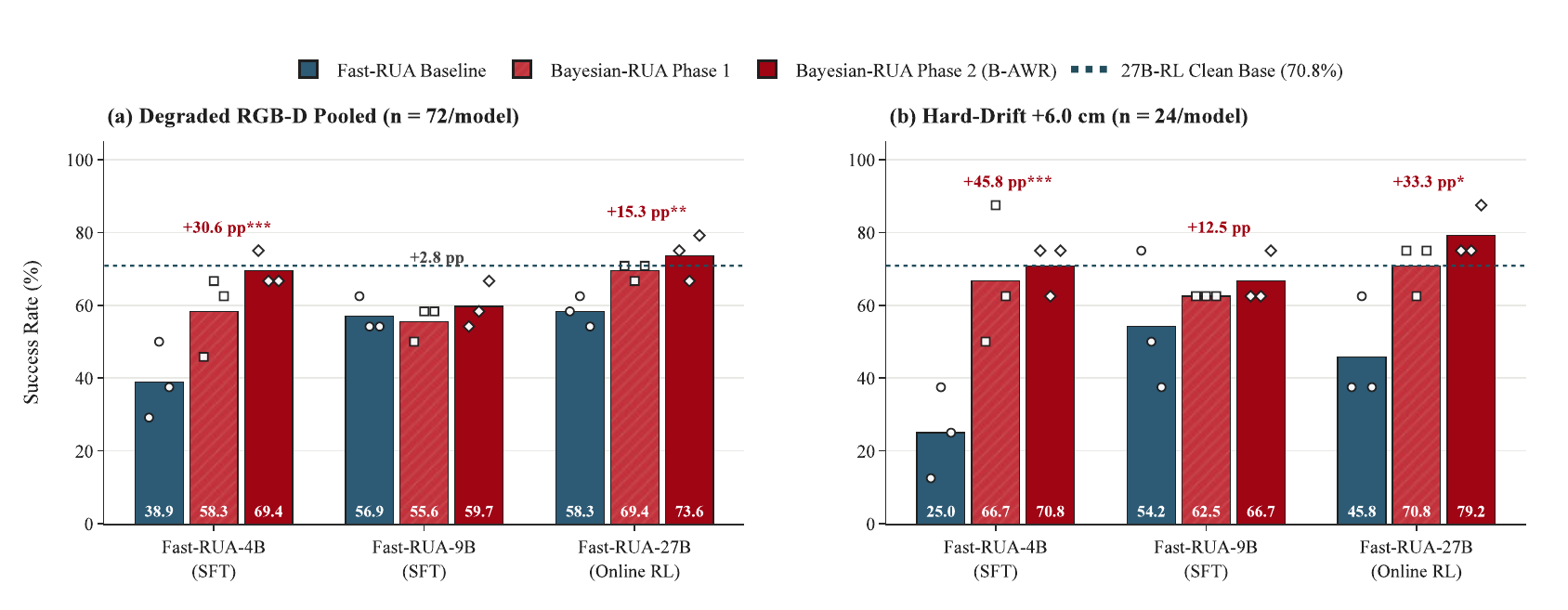}
  \caption{\textbf{Three-Scale Progression on LIBERO-PRO (Fast-RUA 4B / 9B / 27B-RL).} Grouped bars show 3-seed mean SR with individual seed outcomes overlaid (circles/squares/diamonds) and exact McNemar significance ($^*p<0.05$, $^{**}p<0.01$, $^{***}p<0.001$). Dotted navy line marks \texttt{Fast-RUA-27B-RL} Clean Baseline (70.8\%). (a)~On Degraded RGB-D Pooled ($n=72$/model), 4B Phase~2 reaches 69.4\% ($+30.6$\,pp) and 27B-RL Phase~2 reaches 73.6\% ($+15.3$\,pp). (b)~Under severe $+6.0$\,cm drift ($n=24$/model), Phase~2 lifts 4B to 70.8\% ($+45.8$\,pp) and 27B-RL to an overall peak of 79.2\% ($+33.3$\,pp).}
  \label{fig:scaling_progression}
\end{figure*}

Table~\ref{tab:main_progression} and Figure~\ref{fig:scaling_progression} report the full three-scale progression on LIBERO-PRO, highlighting three main findings.

\paragraph{1. Online-RL 27B-RL collapses under depth drift and recovers monotonically across Phases~1 and~2.}
Under $+6.0$\,cm optical-axis drift, flagship online-RL \texttt{Fast-RUA-27B-RL} drops by 25.0\,pp (70.8\% $\to$ 45.8\%), spending 16.4 turns and 395.5\,s per episode on empty grasps and table collisions. Zero-training Phase~1 restores Hard-Drift SR to 70.8\% ($+25.0$\,pp, 7W/1L) and lifts Degraded Pooled SR from 58.3\% to 69.4\% ($+11.1$\,pp). Adding Phase~2 KL-anchored B-AWR extends these gains monotonically across all degraded regimes while restoring exact Clean parity: Clean returns to 70.8\% (0W/0L), Noisy climbs 64.6\% $\to$ 68.8\% $\to$ 70.8\% ($+6.2$\,pp, 4W/1L), Hard-Drift reaches \textbf{79.2\%} ($+33.3$\,pp, 9W/1L, $p=0.0215$) while cutting turns by \textbf{$-$36.6\%} ($16.4\to 10.4$) and wall time by \textbf{$-$36.4\%} ($395.5\to 251.5$\,s), and Degraded Pooled reaches \textbf{73.6\%} ($+15.3$\,pp, 13W/2L, $p=0.0074$). On LIBERO-Spatial Hard-Drift alone, 27B-RL rises from 16.7\% to 100.0\% (Appendix Table~\ref{tab:per_suite}).

\paragraph{2. Cross-capacity B-AWR distillation lets 4B catch 6.75$\times$ larger 27B-RL.}
On \texttt{Fast-RUA-4B}, Phase~1 alone boosts Hard-Drift by $+41.7$\,pp ($25.0\%\to 66.7\%$, 11W/1L, $p=0.0063$) and Degraded Pooled by $+19.4$\,pp ($p=0.0043$). Distilling 133 posterior-annotated 9B Phase~1 trajectories into 4B via Phase~2 B-AWR lifts every regime further: Clean rises from 58.3\% to \textbf{70.8\%} ($+12.5$\,pp, 7W/1L), Noisy rises $+22.9$\,pp ($45.8\%\to 68.8\%$, $p=0.0074$), and Hard-Drift reaches \textbf{70.8\%} ($+45.8$\,pp, 11W/0L, $p=0.0010$) while cutting active wrist probes $8\times$ ($0.96\to 0.12$). As a result, 4B Phase~2 matches the 6.75$\times$ larger unaugmented \texttt{Fast-RUA-27B-RL} Clean baseline (70.8\% vs.\ 70.8\%) and outperforms 27B-RL Baseline by $+11.1$\,pp on Degraded Pooled (69.4\% vs.\ 58.3\%).

\paragraph{3. Tight reverse-KL anchoring explains the 9B vs.\ 27B-RL contrast (Theorem~\ref{thm:bawr}).}
On 9B, Phase~2 improves Clean to 72.9\% (2W/0L) and Hard-Drift to 66.7\% ($+12.5$\,pp), whereas 2-epoch full-layer LoRA with looser KL ($\beta_{\text{KL}}=0.06$, validation $\text{KL}=0.0594$) mildly overfits long-horizon Noisy \texttt{libero\_10} ($50.0\%\to 25.0\%$), leaving Noisy at 56.2\% ($-2.1$\,pp vs.\ Baseline, $+4.1$\,pp vs.\ Phase~1). Following Eq.~\eqref{eq:clean_bound}, restricting 27B-RL Phase~2 to Attention-only LoRA, 1 epoch, and $\beta_{\text{KL}}=0.12$ holds validation reverse KL at \textbf{0.00035} (170$\times$ smaller than 9B; Appendix Figure~\ref{fig:phase2_dynamics}), eliminating overfitting and preserving 0W/0L Clean parity alongside $+33.3$\,pp Hard-Drift gains.

\subsection{Calibration Accuracy, Active-Probe Ablation, and Zero-Shot RoboCasa~365}
\label{sec:exp_ablation}

\begin{figure*}[t]
  \centering
  \includegraphics[width=\textwidth]{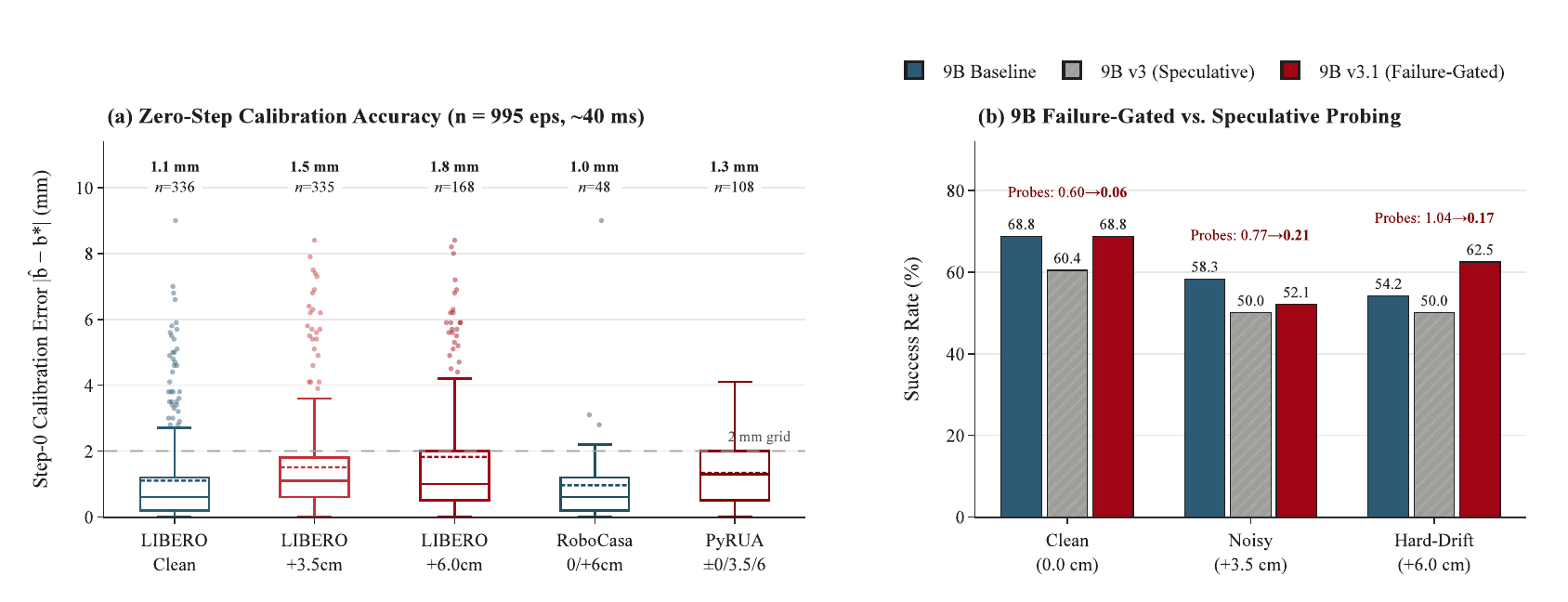}
  \caption{\textbf{Zero-Step Calibration Precision and Capacity $\times$ Active-Probe Scaling Ablation.} (a)~Step-0 1D mixture calibration error $| \hat{b} - b^\star |$ across 995 Bayesian episodes remains below the 2\,mm grid step (dashed line) across all benchmarks and signed drifts. (b)~On strong \texttt{Fast-RUA-9B}, speculative probing (\texttt{v3}) drains step budgets and drops Clean SR by $-8.3$\,pp; switching to failure-gated probing (\texttt{v3.1}) cuts probe rate $10\times$ ($0.60\to 0.06$), restores exact Clean parity (68.8\%), and boosts Hard-Drift by $+12.5$\,pp over \texttt{v3}.}
  \label{fig:calibration_ablation}
\end{figure*}

\paragraph{Step-0 Calibration Across 995 Bayesian Episodes.}
Figure~\ref{fig:calibration_ablation}(a) aggregates Step-0 calibration residuals $| \hat{b} - b^\star |$ across 995 Bayesian episodes spanning LIBERO-PRO (Fast-RUA, $n=839$), RoboCasa~365 ($n=48$), and PyRUA-Lean ($n=108$). Running in 37--45\,ms with 0 simulation steps, the 1D inlier--outlier mixture calibrator stays below our 2\,mm grid step across all five benchmark-regime groups (\textbf{1.0--1.8\,mm} group MAE; 0.7--2.0\,mm across individual cells in Tables~\ref{tab:main_progression}--\ref{tab:cross_harness}), confirming Proposition~\ref{prop:calib} on both narrow-baseline tabletop views (\texttt{agentview}$\leftrightarrow$\texttt{wrist}) and wide-baseline stereo (\texttt{left}$\leftrightarrow$\texttt{right}).

\paragraph{Model-Capacity $\times$ Active-Probe Ablation.}
Figure~\ref{fig:calibration_ablation}(b) directly tests Proposition~\ref{prop:mda_bed}(iii) on \texttt{Fast-RUA-9B} (120 pairs). Allowing speculative Turn-1 wrist verification (\texttt{v3}, 0.60--1.04 probes/episode) benefits the weaker 4B model ($+41.7$\,pp Hard-Drift) but \emph{hurts} 9B across every regime ($-8.3$\,pp Clean, $-8.3$\,pp Noisy, $-4.2$\,pp Hard-Drift) because unnecessary arm motions consume tight 220--300 step budgets. Enforcing failure-gated probing (\texttt{v3.1}) reduces 9B probe frequency to 0.06--0.21/episode, immediately restoring exact Clean parity ($68.8\%$, 0W/0L) and swinging Hard-Drift from $50.0\%$ to \textbf{62.5\%} ($+12.5$\,pp over \texttt{v3}, $+8.3$\,pp over Baseline). Residual 9B Noisy Phase~1 losses concentrate on narrow bowl rims in \texttt{LIBERO-Spatial}, where a $\approx$5\,mm photometric shift alters rim contact—precisely the mismatch mitigated by Phase~2 conditioning.

\paragraph{Zero-Shot Cross-Benchmark Transfer to RoboCasa~365.}
Table~\ref{tab:robocasa} evaluates \texttt{Fast-RUA-9B} (zero-skill, no RoboCasa tuning) on 8 unseen kitchen tasks (96 episodes, test seeds \texttt{20--22}) on the 3-camera \texttt{PandaOmron} mobile manipulator. Step-0 calibration automatically switches to wide-baseline \texttt{left}$\leftrightarrow$\texttt{right} stereo, succeeding on \textbf{48/48 (100\%)} unseen kitchens with \textbf{0.07\,cm} Clean MAE and \textbf{0.13\,cm} Hard-Drift MAE. Mobile-base reachability (\texttt{robot.drive()}) dominates failure on articulated cabinets, drawers, and faucets for both methods, keeping aggregate SR at 2--3/24 episodes (12.5\% vs.\ 8.3\% Clean; 8.3\% vs.\ 8.3\% Hard-Drift). On the reachable pick-and-place task (\texttt{PickPlaceCounterToStove}), Baseline drops from 66.7\% to 33.3\% under $+6.0$\,cm drift, while Bayesian-RUA holds at \textbf{66.7\%} ($+33.3$\,pp).

\begin{table}[t]
\centering
\caption{\textbf{Zero-Shot Generalization on RoboCasa~365} (\texttt{pretrain50} test seeds \texttt{20--22}, 8 unseen kitchen tasks, 3-camera \texttt{PandaOmron}, zero-skill 9B). Wide-baseline \texttt{left}$\leftrightarrow$\texttt{right} Step-0 calibration succeeds on 48/48 kitchens with $\le 1.3$\,mm MAE and rescues \texttt{PickPlaceCounterToStove} under $+6.0$\,cm drift.}
\label{tab:robocasa}
\small
\setlength{\tabcolsep}{3.0pt}
\resizebox{\columnwidth}{!}{%
\begin{tabular}{lccccc}
\toprule
\textbf{Regime} & \textbf{Calib} & \textbf{MAE} & \textbf{All 8 Tasks} & \textbf{PickPlace} & \textbf{Probes} \\
\midrule
Clean (0\,cm) & 24/24 & \bestmetric{0.07\,cm} & 12.5$\to$8.3 & 66.7$\to$66.7 & 0.21 \\
Hard (+6\,cm) & 24/24 & \bestmetric{0.13\,cm} & 8.3$\to$8.3 & 33.3$\to$\bestmetric{66.7} & 0.33 \\
\bottomrule
\end{tabular}%
}
\end{table}

\subsection{Zero-Training Transfer to \texttt{PyRUA-Lean}}
\label{sec:exp_portability}

\begin{figure*}[t]
  \centering
  \includegraphics[width=\textwidth]{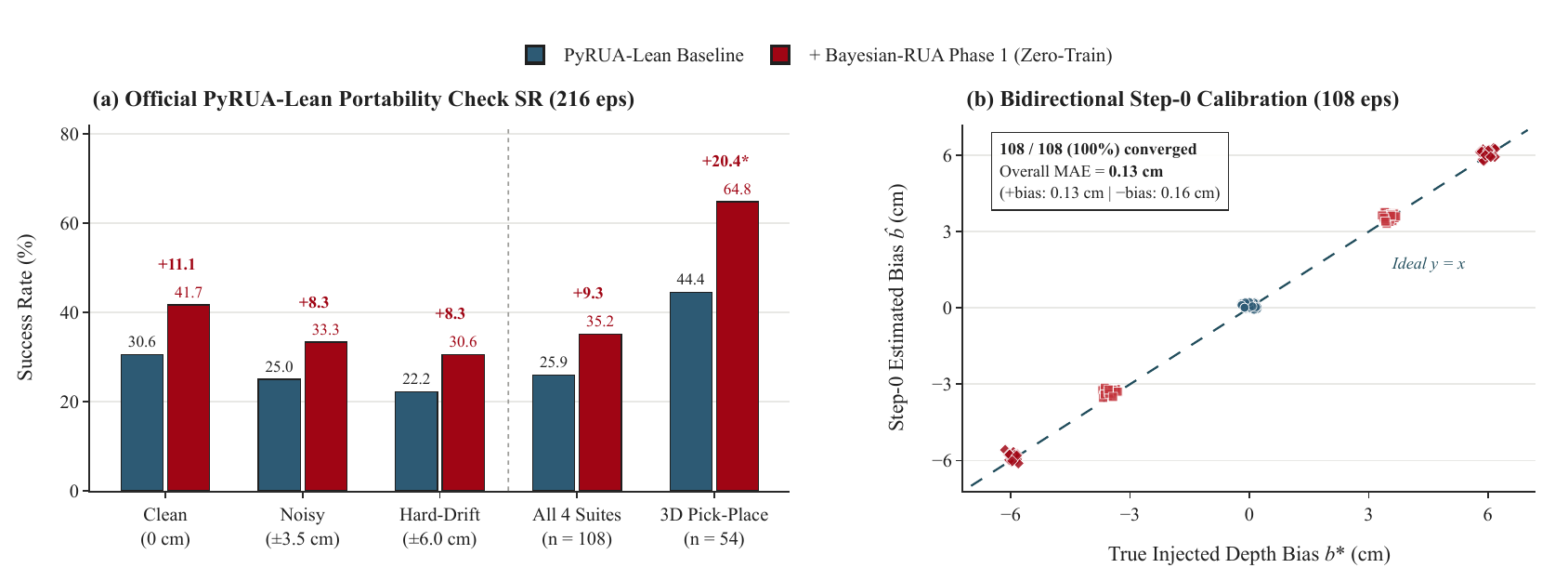}
  \caption{\textbf{Zero-Training Phase~1 Transfer on Official \texttt{PyRUA-Lean} (216 Episodes).} (a)~Attaching the identical Phase~1 kernel boosts SR in every regime and reaches $+20.4$\,pp on 3D pick-and-place suites ($^*p=0.0347$). (b)~Step-0 1D mixture calibration converges on 108/108 episodes across symmetric positive and negative drifts ($\pm 3.5$, $\pm 6.0$\,cm) with 0.13\,cm overall MAE.}
  \label{fig:cross_harness_pyrua}
\end{figure*}

To verify portability across RUA harnesses, we attach the identical zero-training Phase~1 core to the official stateful Python-cell \texttt{PyRUA-Lean} harness running an unmodified open-weight stack (\texttt{PyRUA-Lean-Coder-v0.1-4B} + \texttt{RLinf-Pi0.5} + \texttt{SAM3}). Table~\ref{tab:cross_harness} and Figure~\ref{fig:cross_harness_pyrua} summarize all 108 paired trials (216 episodes, 0 errors).

\begin{table*}[t]
\centering
\caption{\textbf{Zero-Training Phase~1 Transfer on Official \texttt{PyRUA-Lean}.} Attaching the identical Phase~1 kernel to official \texttt{PyRUA-Lean} (stateful Python cells, open-weight 4B coder + frozen $\pi_{0.5}$ + SAM3) improves SR, turns, and wall time across every regime over 108 paired LIBERO-PRO \texttt{\_swap} trials (216 episodes, 3 seeds, 0 errors), with 108/108 (100\%) bidirectional Step-0 calibration convergence ($0.13$\,cm MAE). Fast-RUA Phase~1 Degraded Pooled rows are shown below for reference ($^*$exact two-sided McNemar $p=0.0347$; $^{**}p=0.0043$).}
\label{tab:cross_harness}
\small
\setlength{\tabcolsep}{4.0pt}
\resizebox{\textwidth}{!}{%
\begin{tabular}{llcccccccc}
\toprule
\textbf{RUA Harness (Open-Weight Stack)} & \textbf{Regime} & \textbf{Pairs} & \textbf{Base (\%)} & \textbf{+Bayes P1 (\%)} & \textbf{$\Delta$SR (pp)} & \textbf{W / L} & \textbf{Turns} & \textbf{Wall (s)} & \textbf{MAE} \\
\midrule
\multirow{5}{*}{\shortstack[l]{\textbf{PyRUA-Lean} (Stateful Cells)\\\footnotesize \texttt{PyRUA-Lean-Coder-4B}\\\footnotesize + \texttt{RLinf-Pi0.5} + \texttt{SAM3}}}
 & Clean (0.0\,cm) & 36 & 30.6 & \gain{\bestmetric{41.7}} & \bestmetric{+11.1} & 5 / 1 & 5.92$\to$6.17 & 391.6$\to$367.4 & 0.11\,cm \\
 & Noisy ($\pm$3.5\,cm) & 36 & 25.0 & \gain{\bestmetric{33.3}} & \bestmetric{+8.3} & 6 / 3 & 6.17$\to$\bestmetric{5.58} & 432.4$\to$\bestmetric{407.4} & 0.15\,cm \\
 & Hard-Drift ($\pm$6.0\,cm) & 36 & 22.2 & \gain{\bestmetric{30.6}} & \bestmetric{+8.3} & 7 / 4 & 6.44$\to$\bestmetric{5.58} & 443.9$\to$\bestmetric{405.5} & 0.14\,cm \\
 & \textit{All-Regime Pooled (4 Suites)} & \textit{108} & \textit{25.9} & \gain{\bestmetric{\textit{35.2}}} & \bestmetric{\textit{+9.3}} & \textit{18 / 8} & \textit{6.18$\to$5.78} & \textit{422.6$\to$393.4} & \textit{0.13\,cm} \\
\cmidrule(lr){2-10}
 & \textit{3D Pick-Place (\textup{\texttt{spatial}}+\textup{\texttt{object}})} & \textit{54} & \textit{44.4} & \gain{\bestmetric{\textit{64.8}}} & \bestmetric{\textit{+20.4$^*$}} & \bestmetric{\textit{17 / 6}} & \textit{5.83$\to$5.39} & \textit{372.4$\to$319.4} & \textit{0.13\,cm} \\
\midrule
\multirow{2}{*}{\shortstack[l]{\textbf{Fast-RUA} (Tool-Calling 3D)\\\footnotesize Reference Zero-Train Phase~1}}
 & 4B Degraded Pooled & 72 & 38.9 & \gain{\bestmetric{58.3}} & \bestmetric{+19.4$^{**}$} & 18 / 4 & 13.64$\to$\bestmetric{10.97} & 152.8$\to$\bestmetric{128.3} & 0.20\,cm \\
 & 27B-RL Degraded Pooled & 72 & 58.3 & \gain{\bestmetric{69.4}} & \bestmetric{+11.1} & 11 / 3 & 14.22$\to$\bestmetric{10.86} & 344.5$\to$\bestmetric{261.8} & 0.15\,cm \\
\bottomrule
\end{tabular}%
}
\end{table*}

Across all four suites, Bayesian-RUA improves PyRUA-Lean across every regime—Clean $30.6\%\to 41.7\%$ ($+11.1$\,pp, 5W/1L), Noisy $\pm 3.5$\,cm $25.0\%\to 33.3\%$ ($+8.3$\,pp), and Hard-Drift $\pm 6.0$\,cm $22.2\%\to 30.6\%$ ($+8.3$\,pp)—raising pooled SR from 25.9\% to \textbf{35.2\%} ($+9.3$\,pp, 18W/8L) while reducing degraded turns by \textbf{$-$11.6\%} ($6.31\to 5.58$) and wall time by $-$7.2\%. Because \texttt{PyRUA-Lean-Coder-4B} scores 0/9 natively on \texttt{libero\_10\_swap} and delegates drawer tasks in \texttt{goal\_swap} to RGB-only $\pi_{0.5}$ skills, isolating the two 3D-perception-governed pick-and-place suites (\texttt{spatial\_swap} + \texttt{object\_swap}, 54 pairs) reveals a statistically significant \textbf{$+20.4$\,pp gain} ($44.4\%\to 64.8\%$, 17W/6L, $p=0.0347$, wall time $-14.2\%$) without hurting the remaining suites. Step-0 calibration converges on \textbf{108/108 (100\%)} episodes across both positive ($0.13$\,cm MAE) and negative ($0.16$\,cm MAE) drifts.

\subsection{Qualitative Mechanism Analysis}
\label{sec:exp_qual}

Turn-by-turn inspection of ten archived paired episodes (full filmstrips and traces in Appendix~\ref{app:cases}) confirms that each Bayesian primitive directly resolves a distinct failure mode:
\begin{itemize}
  \item \textbf{Step-0 Calibration + M-open + GP-UCB (Cases~1 \& 4--5):} Under $+6.0$\,cm drift on \texttt{libero\_goal\_t1}, Fast-RUA-4B localizes the plate at $z = -6.1$\,cm underground and loops six empty grasps until timeout (300/300 steps), while Fast-RUA-9B under $+3.5$\,cm drift enters a 27-turn loop at the same drifted coordinate (35 turns, 463.9\,s). Bayesian-RUA estimates $+5.97$\,cm in 40.9\,ms, triggers M-open rim switching after contact blocks, and grasps cleanly via GP-UCB—cutting 9B turns $7\times$ ($35\to 5$) and wall time $9.5\times$ ($463.9\to 49.0$\,s).
  \item \textbf{BED Active Verification \& Cross-View Fallback (Cases~2 \& 10):} When SAM3 drops detections on fixed cameras, BED wrist verification (Fast-RUA, $-63\%$ turns) and failure-gated wrist fallback (PyRUA-Lean, $-81.8\%$ turns, $-80.3\%$ calls) immediately rescue the target pose.
  \item \textbf{Zero-Shot Stereo \& Long-Horizon Phase~2 (Cases~6--9):} On unseen RoboCasa~365 (\texttt{PickPlaceCounterToStove}, Case~6), \texttt{left}$\leftrightarrow$\texttt{right} calibration achieves $0.0$\,mm error ($+6.00$\,cm in 37.4\,ms), cutting wall time by $-63\%$. On dual-object \texttt{libero\_10\_t1} (Case~7), where both 4B Baseline (21 turns) and Phase~1 (15 turns, 3 probes) exhaust the 520-step budget, 4B Phase~2 trusts \texttt{[BayesState]} with 0 probes and finishes in 11 turns (336/520 steps, $-48\%$ turns). On PyRUA-Lean, symmetric $+6.0$\,cm (Case~8) and $-6.0$\,cm (Case~9) drifts are cured to $0.1$--$2.3$\,mm accuracy, slashing simulation steps by 83--84\%.
\end{itemize}

\section{Conclusion}
\label{sec:conclusion}

We introduced \textbf{Bayesian-RUA}, a posterior-guided epistemic control layer that addresses the point-estimate perception and open-loop retry limitations of Robot-Use Agents. Phase~1 combines zero-step mixture depth calibration, five-mode MDA failure tracking, failure-gated BED verification, GP-UCB grasp optimization, and M-open escalation to provide formal calibration, regret, and anti-loop guarantees without retraining. Phase~2 exposes compact \texttt{[BayesState]} telemetry and adapts open-weight policies via KL-anchored B-AWR with clean non-degradation bounds. Across 1,992 paired episodes spanning Fast-RUA (4B, 9B, 27B-RL) on LIBERO-PRO and unseen RoboCasa~365 kitchens plus zero-training transfer to PyRUA-Lean, Bayesian-RUA recovers severe depth drift to sub-2\,mm MAE, lifts 27B-RL Hard-Drift success from 45.8\% to 79.2\% with 0W/0L clean parity, enables 4B Phase~2 distillation to match 27B-RL clean accuracy, and adds $+20.4$\,pp on PyRUA-Lean 3D pick-and-place. Together, these results show that explicit in-episode uncertainty reasoning is a practical foundation for reliable embodied autonomy under imperfect physical sensing.

\section*{Limitations}
\label{sec:limitations}

Our study has three main limitations.

\paragraph{Simulation Scope and High-Frequency Dexterous Control.}
All 1,992 paired episodes run in MuJoCo-based simulation benchmarks (LIBERO-PRO and RoboCasa~365) under injected optical-axis depth bias, Gaussian depth noise, and external-camera mask dropouts. Validation on physical dual-arm hardware and multi-fingered dexterous hands remains future work. Because Bayesian-RUA operates above high-level Python and tool-calling primitives, its physical dexterity is bounded by the underlying low-frequency end-effector controllers and does not replace high-frequency force or tactile feedback loops.

\paragraph{Mobile-Base Reachability and Articulated Mechanics.}
In zero-skill RoboCasa~365 evaluation, wide-baseline \texttt{left}$\leftrightarrow$\texttt{right} Step-0 calibration converges on all 48 unseen kitchens ($\le 1.3$\,mm MAE), yet task success on cabinet doors, drawers, and sink faucets remains bottlenecked by mobile-base navigation (\texttt{robot.drive()}) reach limits and articulated joint mechanics rather than 3D point estimation alone. Extending the latent state from optical-axis bias and grasp offsets to base-pose uncertainty and articulation-axis posteriors is a natural next step.

\paragraph{Offline B-AWR Budget vs.\ Online Belief-Conditioned RL.}
Phase~2 trains offline KL-anchored B-AWR on 133--142 successful Phase~1 trajectories under a modest compute budget. Tight reverse-KL anchoring ($\beta_{\text{KL}}=0.12$) eliminates overfitting and yields strong gains on 4B and 27B-RL, while coupling \texttt{[BayesState]} conditioning with online simulation RL (such as belief-aware GRPO) could push high-capacity performance further.

\section*{Ethical Considerations}
\label{sec:ethics}

All experiments in this work are performed exclusively in open-source robotic simulation environments (LIBERO-PRO and RoboCasa~365) using publicly available open-weight vision-language models, involving no human subjects, private personal data, or live hazardous physical actuation. Improving perception calibration and bounded failure recovery is generally beneficial for safe physical deployment, as it prevents robotic manipulators from repeatedly slamming into table surfaces or executing blind actions under drifted sensors. Nevertheless, any transfer of Bayesian-RUA to real-world hardware must remain paired with hardware-level torque limits, workspace geofencing, and emergency-stop safeguards, because epistemic confidence estimates can still fail under out-of-distribution sensor malfunctions not covered by our five-mode hypothesis set.

\section*{Use of AI Assistants}
\label{sec:llm_usage}

Large language models were used strictly as research engineering and editing assistants during codebase refactoring, LaTeX formatting, and prose polishing. All experimental designs, theoretical formulations, mathematical proofs, code executions, paired evaluations, and quantitative claims were independently verified against deterministic simulation logs by the authors, who take full responsibility for the integrity and accuracy of the manuscript.

\clearpage
\bibliography{custom}

\clearpage
\appendix
\section*{Supplementary Material Overview}

This supplementary material provides complete theoretical derivations, implementation parameters, fine-grained benchmark breakdowns, and paired qualitative trajectories supporting the main paper:
\begin{itemize}
  \item \textbf{Appendix~\ref{app:theory}}: Formal assumptions and rigorous proofs for the Master Suboptimality Decomposition (Eq.~\ref{eq:master_decomp}), Propositions~\ref{prop:calib}--\ref{prop:gpucb} (Phase~1), and Theorem~\ref{thm:bawr} (Phase~2).
  \item \textbf{Appendix~\ref{app:impl}}: Exact Phase~1 probability tables, GP-UCB grid parameters, and thin harness adapter interface, Phase~2 B-AWR training hyperparameters and validation NLL/KL dynamics (Figure~\ref{fig:phase2_dynamics}), per-suite LIBERO-PRO breakdowns (Table~\ref{tab:per_suite}), and positioning against frontier RUAs (Table~\ref{tab:frontier_pareto}).
  \item \textbf{Appendix~\ref{app:cases}}: Paired qualitative case studies (Cases~1--10) with multi-turn simulation filmstrips spanning Fast-RUA (4B/9B), RoboCasa~365 zero-shot kitchens, Phase~2 long-horizon \texttt{LIBERO-10}, and \texttt{PyRUA-Lean}.
\end{itemize}

\section{Formal Assumptions and Theoretical Proofs}
\label{app:theory}

This appendix establishes the formal conditions and proofs behind the main paper's three-term suboptimality decomposition and convergence results, strictly aligned with the exact Phase~1 (\texttt{BayesianDepthCalibrator}, \texttt{BayesianMDAController}, \texttt{BayesianGraspOffsetOptimizer}) and Phase~2 (KL-anchored B-AWR) algorithms.

\subsection{Master Suboptimality Decomposition}
\label{app:master_decomp}

Let $\mathcal{E}(z)$ denote the true episodic manipulation Belief-POMDP with latent physical parameters $z = (b^\star, h^\star, f^\star)$, horizon $H_{\max}$, and bounded per-turn reward $r_t \in [0, R_{\max}]$. Let $\hat{\mathcal{E}}$ denote the perceived environment induced by bias estimate $\hat{b}$, and let $\pi_{\mathrm{ref}}^{\mathrm{B}}$ denote the frozen base policy augmented with Phase~1 epistemic interventions while $\pi^\star(\cdot \mid o, \mathcal{B}_t^\star)$ is the Bayes-optimal belief-conditioned policy under exact physical geometry $\mathcal{E}$.

\begin{proof}[Derivation of Eq.~\eqref{eq:master_decomp}]
Inserting intermediate value terms between $\pi^\star$ on $\mathcal{E}$ and deployed policy $\pi_\theta$ on $\hat{\mathcal{E}}$ yields the telescoping identity:
\begin{equation}
\begin{aligned}
  J(\pi^\star, \mathcal{E}) &- J(\pi_\theta, \hat{\mathcal{E}}) \\
  &= \big[J(\pi^\star, \mathcal{E}) - J(\pi^\star, \hat{\mathcal{E}})\big] \\
  &\quad + \big[J(\pi^\star, \hat{\mathcal{E}}) - J(\pi_{\mathrm{oracle}}^{\mathcal{B}}, \hat{\mathcal{E}})\big] \\
  &\quad + \big[J(\pi_{\mathrm{oracle}}^{\mathcal{B}}, \hat{\mathcal{E}}) - J(\pi_\theta, \hat{\mathcal{E}})\big],
\end{aligned}
\end{equation}
where $\pi_{\mathrm{oracle}}^{\mathcal{B}}$ uses the deployed policy family equipped with oracle fault identification and offset selection. Assuming $L_{\text{geom}}$-Lipschitz continuity of the physical transition kernel with respect to 3D target localization error $\|\hat{\mathbf{X}} - \mathbf{X}^\star\|_2 \le c_{\text{proj}} |\hat{b} - b^\star|$, the Simulation Lemma bounds the first term by $\mathcal{R}_{\text{calib}}(b^\star) \le C_{\text{geom}} \mathbb{E}[|\hat{b} - b^\star|]$. The second term captures cumulative diagnostic and retry regret $\mathcal{R}_{\text{epistemic}}(h^\star, \Delta)$ incurred before resolving latent failure mode $h^\star$ and local grasp surface $f^\star$. The third term $\mathcal{R}_{\text{policy}}(\pi_\theta \mid \mathcal{B}_t)$ is the policy suboptimality gap relative to optimal belief-conditioned execution. Taking upper bounds across the three terms yields Eq.~\eqref{eq:master_decomp}.
\end{proof}

\subsection{Proof of Proposition~\ref{prop:calib} (Step-0 Mixture Calibration)}
\label{app:prop1}

\begin{assumption}[Two-View Geometric Identifiability]
\label{assump:calib}
(a)~The true optical-axis bias lies in the compact grid range $b^\star \in [-B, B]$ ($B=8$\,cm) with grid spacing $\Delta_{\mathrm{grid}} = 2$\,mm and non-zero prior density $p_0(b) > 0$. (b)~A fraction $\rho_{\mathrm{in}} > 0$ of sampled foreground pixels are co-visible non-occluded Lambertian inliers whose viewing rays form parallax angle $\angle(\mathbf{r}_{1,i}, \mathbf{r}_{2,i}) \ge \theta_{\min} > 0$, while remaining pixels arise from an uninformative outlier distribution with density $p_{\mathrm{out}}$.
\end{assumption}

\begin{proof}[Proof of Proposition~\ref{prop:calib}]
Consider an inlier pixel $i$ with true depth $d_{1,i}^\star = d_{1,i}^{\text{raw}} - b^\star$. Evaluating candidate bias $b$ perturbs the back-projected 3D point along ray $\mathbf{r}_{1,i}$ by $\Delta\mathbf{X}_i(b) = (b^\star - b)\mathbf{r}_{1,i}$. Reprojecting $\mathbf{X}_i(b)$ into view $v_2$ induces a depth residual along camera~2's optical axis $\hat{\mathbf{z}}_2$:
\begin{equation}
  e_{d,i}(b) = (b^\star - b)\big(1 - \mathbf{r}_{1,i}^\top \hat{\mathbf{z}}_2\big) + \varepsilon_{d,i},
\end{equation}
plus an epipolar pixel shift proportional to $|b^\star - b| \sin\theta_i / z_{2,i}^\star$. Because $\mathbf{r}_{1,i}$ and $\hat{\mathbf{z}}_2$ are separated by parallax angle $\theta_i \ge \theta_{\min} > 0$, at least one of the geometric residual components satisfies $\|e_i(b)\|_2 \ge c_0 \sin\theta_{\min} |b - b^\star|$ for a positive camera-geometry constant $c_0$.

Define the single-pixel mixture likelihood $\ell(e_i; b) = (1-\pi_{\mathrm{out}})\exp(-\frac{e_{d,i}^2}{2\sigma_d^2} - \frac{\|\mathbf{e}_{c,i}\|^2}{2\sigma_c^2}) + \pi_{\mathrm{out}}$. Let $b_0 \in \mathcal{G}$ be the nearest grid point to $b^\star$ ($|b_0 - b^\star| \le \Delta_{\mathrm{grid}}/2$). By Gibbs' inequality and the strict positivity of $\rho_{\mathrm{in}}$, for any grid point $b \in \mathcal{G}$ with $|b - b^\star| > \epsilon > \Delta_{\mathrm{grid}}$, the expected log-likelihood gap satisfies
\begin{equation}
\begin{aligned}
  &\mathbb{E}\!\left[\log \frac{\ell(e_i; b_0)}{\ell(e_i; b)}\right] \\
  &\;= D_{\mathrm{KL}}(p_{b^\star} \| p_b) - D_{\mathrm{KL}}(p_{b^\star} \| p_{b_0}) \\
  &\;\ge c_1 \rho_{\mathrm{in}} \sin^2\theta_{\min}\,(b - b^\star)^2
\end{aligned}
\end{equation}
for some $c_1 > 0$. With effective independent sample size $N_{\mathrm{eff}} = \alpha_N N$, Hoeffding's inequality on the bounded log-likelihood ratio $\big|\log \frac{\ell(\cdot; b_0)}{\ell(\cdot; b)}\big| \le \log(1/\pi_{\mathrm{out}})$ implies that the posterior mass outside an $\epsilon$-neighborhood of $b^\star$ decays as
\begin{equation}
\begin{aligned}
  P(|b - b^\star| > \epsilon \mid v_1, v_2)
  &\le |\mathcal{G}| \exp\!\big(-c_2 N_{\mathrm{eff}} \rho_{\mathrm{in}} \\
  &\qquad \cdot \sin^2\theta_{\min}\,\epsilon^2\big),
\end{aligned}
\end{equation}
giving posterior mean error $\mathbb{E}[|\hat{b} - b^\star|] = \mathcal{O}(\Delta_{\mathrm{grid}} + N_{\mathrm{eff}}^{-1/2})$.

For outlier robustness, define $g(e_d) = (1-\pi_{\mathrm{out}})\exp(-\frac{e_d^2}{2\sigma_d^2} - \frac{\|\mathbf{e}_c\|^2}{2\sigma_c^2})$. Differentiating the single-pixel log-likelihood with respect to depth residual $e_d$ yields:
\begin{equation}
  \psi(e_d) = -\frac{\partial}{\partial e_d}\log \ell(e_d) = \frac{e_d}{\sigma_d^2} \cdot \frac{g(e_d)}{g(e_d) + \pi_{\mathrm{out}}}.
\end{equation}
Since $\pi_{\mathrm{out}} > 0$, $\lim_{|e_d|\to\infty} \psi(e_d) = 0$ and $\sup_{e_d} |\psi(e_d)| < \infty$. Thus Eq.~\eqref{eq:mixture_calib} is a redescending M-estimator~\citep{huber1981robust} whose influence from occluded or background-jump pixels is strictly bounded and vanishes for gross outliers.
\end{proof}

\subsection{Proof of Proposition~\ref{prop:mda_bed} (MDA, BED, and Capacity Scaling)}
\label{app:prop2}

\begin{assumption}[Fault Identifiability]
\label{assump:mda}
Within a fixed subgoal governed by true mode $h^\star \in \mathcal{H}$, evidence observations $e_t$ are conditionally independent given $h^\star$ and satisfy $\min_{h \neq h^\star} D_{\mathrm{KL}}(P(\cdot \mid h^\star) \,\|\, P(\cdot \mid h)) \ge \kappa > 0$.
\end{assumption}

\begin{proof}[Proof of Proposition~\ref{prop:mda_bed}]
\textbf{(i)~Identification and Mixing Stability.} Without mixing ($\eta=0$), the log posterior odds against any false hypothesis $h \neq h^\star$ follow a random walk with negative drift:
\begin{equation}
\begin{aligned}
  &\mathbb{E}_{h^\star}\!\left[\log \frac{P_t(h)}{P_t(h^\star)}\right] \\
  &\;= \log \frac{P_0(h)}{P_0(h^\star)} - t\,D_{\mathrm{KL}}\!\big(P(\cdot|h^\star)\|P(\cdot|h)\big) \\
  &\;\le \log \frac{P_0(h)}{P_0(h^\star)} - \kappa t,
\end{aligned}
\end{equation}
locking onto $h^\star$ with error $\le \delta$ within $\mathcal{O}(\kappa^{-1}\log(|\mathcal{H}|/\delta))$ turns. With transition mixing $\tilde{P}_{t-1} = (1-\eta)P_{t-1} + \eta P_0$, every hypothesis maintains floor $\tilde{P}_{t-1}(h) \ge \eta P_0(h) > 0$, so upon a subgoal switch $h_1^\star \to h_2^\star$, the initial log-odds deficit is bounded by $\log(\eta P_0(h_2^\star))^{-1}$, guaranteeing finite recovery time while incurring at most $\mathcal{O}(\eta/\kappa)$ steady-state lag.

\textbf{(ii)~Finite BED Termination.} Conditional mutual information satisfies $0 \le I(H; Y_a \mid P_t) \le H(P_t)$ and is strictly concave in $P_t$, vanishing at all simplex vertices ($H(P_t) = 0$). Whenever probing concentrates $P_t$ such that $H(P_t) < \gamma C(a)/\lambda$ and $\mathbb{E}_{P_t}[\Delta R \mid \texttt{probe}] - \mathbb{E}_{P_t}[\Delta R \mid \texttt{continue}] \le 0$, Eq.~\eqref{eq:bed_utility} yields $U(\texttt{probe} \mid P_t) < U(\texttt{continue} \mid P_t)$, terminating probing automatically in finitely many steps.

\textbf{(iii)~Model-Capacity $\times$ Active-Probe Threshold.} Let a backbone achieve clean one-shot success probability $p_{\mathrm{base}}$ without probing, and suppose an active probe consumes step fraction $c_{\text{step}} > 0$ (reducing remaining budget success margin by $\alpha_c p_{\mathrm{base}}$) while rescuing failures with probability $q_{\text{rescue}}$ (expected gain $(1 - p_{\mathrm{base}}) q_{\text{rescue}}$). The unconditional expected net utility difference between probing and continuing in clean regimes is:
\begin{equation}
  \Delta U(p_{\mathrm{base}}) = (1 - p_{\mathrm{base}}) q_{\text{rescue}} - \alpha_c p_{\mathrm{base}},
\end{equation}
which is strictly decreasing in $p_{\mathrm{base}}$ with unique critical threshold $p_{\mathrm{crit}} = \frac{q_{\text{rescue}}}{q_{\text{rescue}} + \alpha_c}$. For low-capacity backbones ($p_{\mathrm{base}} < p_{\mathrm{crit}}$), $\Delta U > 0$; for high-capacity backbones ($p_{\mathrm{base}} > p_{\mathrm{crit}}$), unconditional probing yields $\Delta U < 0$. Gating active probes strictly on observed physical failures or blackouts sets the clean probing rate near zero for strong policies while retaining the full rescue gain $(1-p_{\mathrm{deg}})q_{\text{rescue}}$ whenever $P_t(\text{nom})$ drops under perturbation.
\end{proof}

\subsection{Proof of Proposition~\ref{prop:gpucb} (GP-UCB and Anti-Loop Bound)}
\label{app:prop3}

\begin{proof}[Proof of Proposition~\ref{prop:gpucb}]
Let $f^\star(\delta)$ lie in the reproducing kernel Hilbert space $\mathcal{H}_k(\Delta)$ of the 3D isotropic RBF kernel $k(\delta, \delta') = \exp(-\|\delta - \delta'\|_2^2 / (2\ell^2))$ with bounded RKHS norm $\|f^\star\|_k \le B_f$ and sub-Gaussian observation noise $\sigma_n$. By Theorem~3 of \citet{srinivas2010gpucb}, setting $\beta_T = 2 B_f^2 + 300 \gamma_T \ln^3(T/\delta_{\text{conf}})$, GP-UCB achieves cumulative regret $R_T = \mathcal{O}(\sqrt{T \beta_T \gamma_T})$ with probability $\ge 1 - \delta_{\text{conf}}$, where the maximum information gain for the 3D RBF kernel satisfies $\gamma_T = \mathcal{O}((\log T)^{d+1}) = \mathcal{O}((\log T)^4)$. Hence $R_T / T \to 0$, whereas a deterministic point-estimate policy repeating the same drifted coordinate suffers linear regret $R_T = \Omega(T)$.

For anti-loop termination, the $5$\,mm exclusion penalty ($-10.0$ on UCB for $\|\delta - \delta_j\|_2 < 5$\,mm) prevents revisiting any previously failed offset neighborhood. Concurrently, the M-open PPC escalation rule triggers deterministically whenever \texttt{consecutive\_failures} $\ge 3$ or \texttt{repeated\_target\_fail} holds at \texttt{consecutive\_failures} $\ge 2$. Therefore, any consecutive sequence of unproductive retries is strictly bounded by $T_{\mathrm{loop}} \le 3$ turns.
\end{proof}

\subsection{Proof of Theorem~\ref{thm:bawr} (KL-Anchored B-AWR)}
\label{app:thm1}

\begin{proof}[Proof of Theorem~\ref{thm:bawr}]
\textbf{(i)~Variational Optimality and Bidirectional KL Projection.} Consider the KL-regularized policy improvement objective at belief-augmented state $s$:
\begin{equation}
\begin{aligned}
  \max_{\pi(\cdot|s)} \;&\mathbb{E}_{a\sim\pi(\cdot|s)}\!\big[A(s,a)\big] \\
  &\quad - \tau D_{\mathrm{KL}}\!\big(\pi(\cdot|s) \,\|\, \pi_{\mathrm{ref}}(\cdot|s)\big).
\end{aligned}
\end{equation}
Forming the Lagrangian with normalization constraint $\sum_a \pi(a|s) = 1$ and setting functional derivatives to zero yields the unique closed-form tilted distribution $\pi^\star(a|s) = \frac{1}{Z(s)}\pi_{\mathrm{ref}}(a|s)\exp(A(s,a)/\tau)$~\citep{peng2019awr}. Projecting $\pi^\star$ onto parameterized LoRA policy $\pi_\theta$ via forward KL $\mathbb{E}_{a\sim\pi^\star}[-\log\pi_\theta(a|s)]$ produces the advantage-weighted cross-entropy term $\mathbb{E}_{\mathcal{D}^+}[w(s,a)(-\log\pi_\theta(a|s))]$ up to normalization, while the explicit $\beta_{\mathrm{KL}} D_{\mathrm{KL}}(\pi_\theta \| \pi_{\mathrm{ref}})$ term adds a strictly convex reverse-KL trust region anchoring $\pi_\theta$ on states sparsely covered by $\mathcal{D}^+$. Clipping $w \in [w_{\min}, w_{\max}]$ bounds gradient second moments against exponential advantage outliers.

\textbf{(ii)~Safe Clean Non-Degradation Bound.} Let $d_{\mathrm{clean}}^{\pi_{\mathrm{ref}}}$ be the state visitation distribution of $\pi_{\mathrm{ref}}$ on clean tasks and $C_H = 2 H_{\max}^2 R_{\max}$. By the Performance Difference Lemma~\citep{kakade2002approximately},
\begin{equation}
\begin{aligned}
  &J_{\mathrm{clean}}(\pi_{\mathrm{ref}}) - J_{\mathrm{clean}}(\pi_\theta) \\
  &\;= \mathbb{E}_{s \sim d_{\mathrm{clean}}^{\pi_{\mathrm{ref}}}} \!\Big[\!\sum_a (\pi_{\mathrm{ref}}(a|s) - \pi_\theta(a|s)) Q^{\pi_\theta}(s,a)\Big] \\
  &\;\le C_H\, \mathbb{E}_{s \sim d_{\mathrm{clean}}^{\pi_{\mathrm{ref}}}}\!\big[\mathrm{TV}(\pi_\theta, \pi_{\mathrm{ref}})\big].
\end{aligned}
\end{equation}
Applying Pinsker's inequality $\mathrm{TV}(\pi_\theta, \pi_{\mathrm{ref}}) \le \sqrt{\frac{1}{2} D_{\mathrm{KL}}(\pi_\theta \| \pi_{\mathrm{ref}})}$ and Jensen's inequality yields Eq.~\eqref{eq:clean_bound}. Note that PyTorch's \texttt{F.kl\_div(ref\_logp, logp, log\_target=True)} evaluates $\sum_v \pi_\theta(v) \log \frac{\pi_\theta(v)}{\pi_{\mathrm{ref}}(v)} = D_{\mathrm{KL}}(\pi_\theta \| \pi_{\mathrm{ref}})$, matching the exact reverse-KL direction required by Eq.~\eqref{eq:clean_bound}. Under PAC-Bayes generalization over $N_{\mathrm{ep}}$ training episodes, empirical-to-test excess risk scales as $\mathcal{O}(\sqrt{(D_{\mathrm{KL}}(\pi_\theta\|\pi_{\mathrm{ref}}) + \log(1/\delta))/N_{\mathrm{ep}}})$, directly explaining why tightening $\beta_{\mathrm{KL}}$ and restricting LoRA rank on 27B-RL ($\text{val KL}=0.00035$) achieves exact 0W/0L clean parity.

\textbf{(iii)~Anti-Collapse Hinge Stability and Convergence.} Define $h(\theta) = \max(0, \bar{\ell}_\theta(a^-|s^-) - \bar{\ell}_{\mathrm{ref}}(a^-|s^-) + m)$. Clearly $h(\theta) \ge 0$ everywhere, and whenever $\bar{\ell}_\theta(a^-|s^-) < \bar{\ell}_{\mathrm{ref}}(a^-|s^-) - m$, $\nabla_\theta h(\theta) = \mathbf{0}$, stopping gradient push before logits diverge to $-\infty$ (unlike unbounded negative NLL). Since every component of $\mathcal{L}_{\text{B-AWR}}(\theta)$ is non-negative (weighted NLL $\ge 0$, KL $\ge 0$, hinge $\ge 0$), $\mathcal{L}_{\text{B-AWR}}(\theta) \ge 0$ is strictly lower-bounded. With $L$-smoothness on the low-rank LoRA subspace, bounded weights $w_{\max}$, and bounded stochastic gradient variance $\sigma_g^2$, cosine-decayed stochastic updates satisfy $\min_{1\le k \le K} \mathbb{E}[\|\nabla \mathcal{L}_{\text{B-AWR}}(\theta_k)\|_2^2] = \mathcal{O}(1/\sqrt{K})$ while keeping $D_{\mathrm{KL}}(\pi_{\theta_k} \| \pi_{\mathrm{ref}})$ bounded inside the level set induced by $\beta_{\mathrm{KL}}$.
\end{proof}

\section{Implementation Details and Extended Results}
\label{app:impl}

\subsection{Phase~1 Epistemic Controller Hyperparameters}

Table~\ref{tab:phase1_params} documents all fixed Phase~1 hyperparameters used identically across LIBERO-PRO, RoboCasa~365, and PyRUA-Lean. No per-task or per-benchmark hyperparameter tuning is performed.

\begin{table}[ht]
\centering
\caption{\textbf{Phase~1 Hyperparameters} (fixed across all harnesses, backbones, and benchmarks).}
\label{tab:phase1_params}
\small
\setlength{\tabcolsep}{3.5pt}
\resizebox{\columnwidth}{!}{%
\begin{tabular}{ll}
\toprule
\textbf{Module / Parameter} & \textbf{Value} \\
\midrule
Step-0 Bias Grid & $[-8, +8]$\,cm, 81 pts ($\Delta = 2$\,mm) \\
Prior $p_0(b)$, Samples $N$ & $\mathcal{N}(0, 5^2\,\text{cm}^2)$, $N \le 1000$, $\alpha_N=\min(1,150/N)$ \\
Mixture $(\sigma_d, \sigma_c, \pi_{\text{out}})$ & $(8\,\text{mm}, 0.08, 0.03)$; valid if $\text{inl} \ge 0.025, \sigma \le 1.5$\,cm \\
Correction Gate & $|\mu| \ge 1.2$\,cm and $|\mu|/\sigma \ge 2.0$; MAD $\ge 2.5$\,mm \\
MDA Prior $P_0$, Mix $\eta$ & $[0.70, 0.08, 0.08, 0.08, 0.06]$, $\eta = 0.18$ \\
BED Weights $(\lambda, \gamma)$ & $\lambda = 0.65$, $\gamma = 0.55$; fast path $P_{\text{nom}} \ge 0.45$ \\
Action Costs $C(a)$ & cont: $0$, offset: $0.12$, esc: $0.14$, probe: $0.22$, replan: $0.25$ \\
GP-UCB $(\ell, \sigma_n^2, \beta)$ & $(1.8\,\text{cm}, 0.04, 2.0)$, 99-pt 3D grid, $5$\,mm excl. \\
M-open PPC Trigger & $\text{streak} \ge 3$ or ($\text{streak} \ge 2 \land \text{repeat}_{<3\text{cm}}$) \\
PyRUA Wrist Fallback & High-confidence threshold $\ge 0.72$ on miss \\
\bottomrule
\end{tabular}%
}
\end{table}

\subsection{Plug-In Harness Adapter Interface}
\label{app:harness_adapter}

Phase~1 interacts solely through a thin harness adapter exposing calibrated camera views, RGB-D back-projection hooks, and text/proprioceptive execution summaries. On \textbf{Fast-RUA} (tool-calling persistent Python 3D harness), the adapter wraps \texttt{robot.measure}, \texttt{robot.goto}, and \texttt{robot.gripper}. On \textbf{PyRUA-Lean} (stateful multi-statement Python cells with a frozen $\pi_{0.5}$ VLA and SAM3), the identical Phase~1 core wraps \texttt{robo.segment} and \texttt{robo.move\_to}, adding failure-gated high-confidence ($\ge 0.72$) cross-view wrist fallback whenever fixed-camera segmentation drops out.

\subsection{Phase~2 B-AWR Training Setup and Convergence Dynamics}

\begin{figure*}[t]
  \centering
  \includegraphics[width=0.95\textwidth]{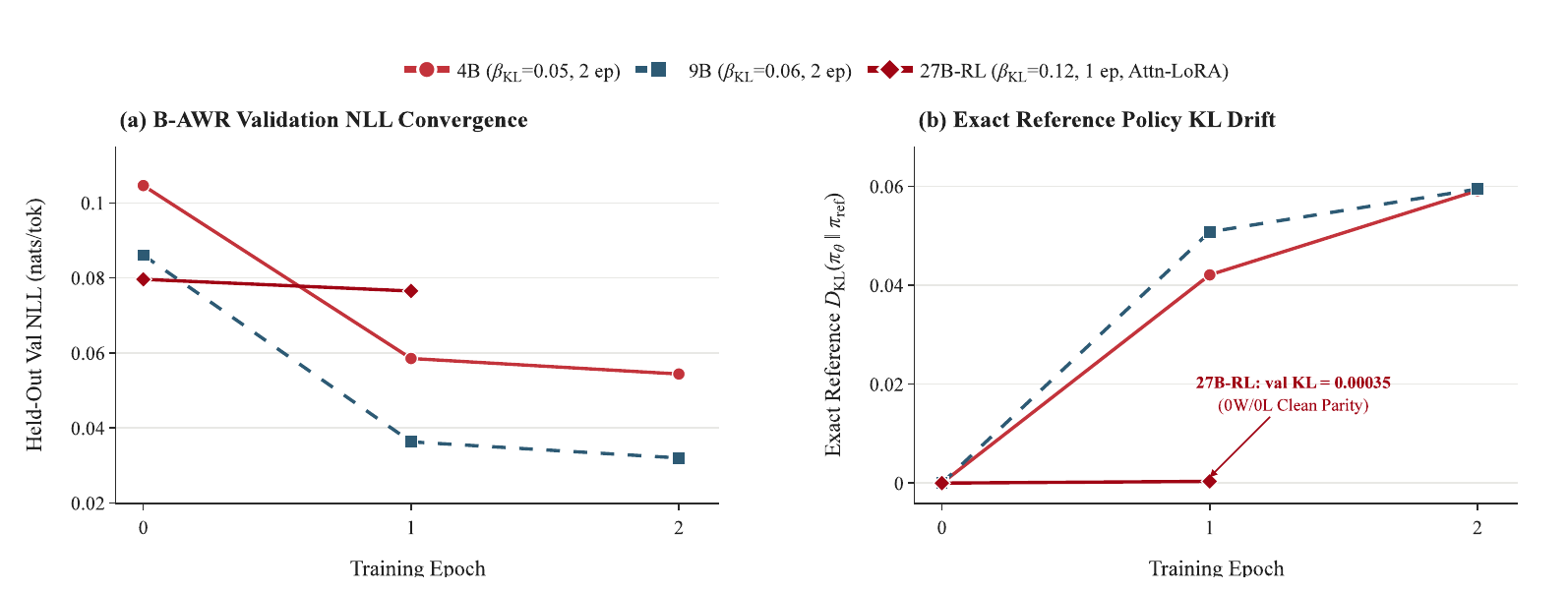}
  \caption{\textbf{Phase~2 B-AWR Validation NLL and Exact Reference Reverse-KL Trajectories.} (a)~Held-out validation NLL decreases smoothly across all three backbones. (b)~Tightening $\beta_{\text{KL}}=0.12$ with 1-epoch Attention-only LoRA on 27B-RL holds exact reverse KL at $0.00035$ ($170\times$ lower than 2-epoch full-LoRA 9B), empirically confirming Theorem~\ref{thm:bawr}'s clean non-degradation guarantee (0W/0L on Clean alongside $+33.3$\,pp on Hard-Drift).}
  \label{fig:phase2_dynamics}
\end{figure*}

Table~\ref{tab:phase2_hparams} summarizes the Phase~2 B-AWR datasets and LoRA configurations across 4B, 9B, and 27B-RL, and Figure~\ref{fig:phase2_dynamics} plots held-out validation NLL and exact reference reverse-KL trajectories during training.

\begin{table}[ht]
\centering
\caption{\textbf{Phase~2 B-AWR Training Hyperparameters} (disjoint training seeds \texttt{10, 11, 12}; zero overlap with eval seeds \texttt{0, 1, 2}).}
\label{tab:phase2_hparams}
\small
\setlength{\tabcolsep}{3.2pt}
\resizebox{\columnwidth}{!}{%
\begin{tabular}{lccc}
\toprule
\textbf{Setting} & \textbf{4B P2} & \textbf{9B P2} & \textbf{27B-RL P2} \\
\midrule
Teacher Rollouts & 133 (9B P1) & 133 (9B P1) & 142 (27B P1) \\
Train Turns ($\mathcal{D}^+/\mathcal{D}^-$) & 999 / 28 & 999 / 28 & 1,077 / 33 \\
LoRA Targets & All linear & All linear & \texttt{q,k,v,o} only \\
LoRA $(r, \alpha)$ & $(32, 64)$ & $(32, 64)$ & $(16, 32)$ \\
Epochs / Steps & 2 / 66 & 2 / 66 & 1 / 35 \\
Reverse KL $\beta_{\text{KL}}$ & 0.05 & 0.06 & \bestmetric{0.12} \\
Val NLL (Init$\to$End) & 0.105$\to$0.054 & 0.086$\to$0.032 & 0.080$\to$0.077 \\
Final Val KL & 0.0591 & 0.0594 & \bestmetric{0.00035} \\
\bottomrule
\end{tabular}%
}
\end{table}

\subsection{Per-Suite LIBERO-PRO Breakdown and Frontier RUA Positioning}

Table~\ref{tab:per_suite} reports the complete per-suite LIBERO-PRO success rates across all four suites (\texttt{spatial}, \texttt{object}, \texttt{goal}, \texttt{libero\_10}), and Table~\ref{tab:frontier_pareto} positions Bayesian-RUA along the four-dimensional frontier (accuracy, API cost, latency, and sensor-drift robustness) relative to contemporary RUA frameworks.

\begin{table*}[t]
\centering
\caption{\textbf{Per-Suite LIBERO-PRO Success Rate Breakdown (\%) for Fast-RUA (Base $\to$ Phase~1 $\to$ Phase~2).} Clean and Noisy evaluate 12 pairs/suite (4 tasks $\times$ 3 seeds); Hard-Drift evaluates 6 pairs/suite (2 tasks $\times$ 3 seeds).}
\label{tab:per_suite}
\small
\setlength{\tabcolsep}{4.8pt}
\begin{tabular}{llcccc}
\toprule
\textbf{Model} & \textbf{Regime} & \textbf{LIBERO-Spatial} & \textbf{LIBERO-Object} & \textbf{LIBERO-Goal} & \textbf{LIBERO-10} \\
\midrule
4B & Clean & 50.0 $\to$ 58.3 $\to$ \bestmetric{75.0} & \bestmetric{100.0} $\to$ \bestmetric{100.0} $\to$ \bestmetric{100.0} & \bestmetric{50.0} $\to$ \bestmetric{50.0} $\to$ 41.7 & 33.3 $\to$ 25.0 $\to$ \bestmetric{66.7} \\
4B & Noisy & 50.0 $\to$ \bestmetric{58.3} $\to$ \bestmetric{58.3} & 91.7 $\to$ \bestmetric{100.0} $\to$ \bestmetric{100.0} & 25.0 $\to$ 41.7 $\to$ \bestmetric{50.0} & 16.7 $\to$ 16.7 $\to$ \bestmetric{66.7} \\
4B & Hard-Drift & 16.7 $\to$ 66.7 $\to$ \bestmetric{83.3} & 33.3 $\to$ \bestmetric{100.0} $\to$ \bestmetric{100.0} & 0.0 $\to$ \bestmetric{50.0} $\to$ 33.3 & 50.0 $\to$ 50.0 $\to$ \bestmetric{66.7} \\
\midrule
9B & Clean & 66.7 $\to$ 66.7 $\to$ \bestmetric{75.0} & \bestmetric{100.0} $\to$ \bestmetric{100.0} $\to$ \bestmetric{100.0} & \bestmetric{50.0} $\to$ \bestmetric{50.0} $\to$ \bestmetric{50.0} & 58.3 $\to$ 58.3 $\to$ \bestmetric{66.7} \\
9B & Noisy & \bestmetric{66.7} $\to$ 33.3 $\to$ 58.3 & 91.7 $\to$ \bestmetric{100.0} $\to$ \bestmetric{100.0} & 25.0 $\to$ \bestmetric{41.7} $\to$ \bestmetric{41.7} & \bestmetric{50.0} $\to$ 33.3 $\to$ 25.0 \\
9B & Hard-Drift & 33.3 $\to$ 50.0 $\to$ \bestmetric{83.3} & \bestmetric{100.0} $\to$ \bestmetric{100.0} $\to$ \bestmetric{100.0} & 0.0 $\to$ \bestmetric{33.3} $\to$ \bestmetric{33.3} & \bestmetric{83.3} $\to$ 66.7 $\to$ 50.0 \\
\midrule
27B-RL & Clean & \bestmetric{75.0} $\to$ 66.7 $\to$ \bestmetric{75.0} & \bestmetric{100.0} $\to$ \bestmetric{100.0} $\to$ \bestmetric{100.0} & \bestmetric{50.0} $\to$ \bestmetric{50.0} $\to$ \bestmetric{50.0} & \bestmetric{58.3} $\to$ \bestmetric{58.3} $\to$ \bestmetric{58.3} \\
27B-RL & Noisy & \bestmetric{75.0} $\to$ 66.7 $\to$ 66.7 & \bestmetric{100.0} $\to$ \bestmetric{100.0} $\to$ \bestmetric{100.0} & 25.0 $\to$ \bestmetric{50.0} $\to$ \bestmetric{50.0} & 58.3 $\to$ 58.3 $\to$ \bestmetric{66.7} \\
27B-RL & Hard-Drift & 16.7 $\to$ 83.3 $\to$ \bestmetric{100.0} & \bestmetric{100.0} $\to$ \bestmetric{100.0} $\to$ \bestmetric{100.0} & 0.0 $\to$ \bestmetric{50.0} $\to$ \bestmetric{50.0} & \bestmetric{66.7} $\to$ 50.0 $\to$ \bestmetric{66.7} \\
\bottomrule
\end{tabular}
\end{table*}

\begin{table*}[t]
\centering
\caption{\textbf{Positioning Across the Four-Dimensional RUA Frontier} (Accuracy, Inference Cost, Latency, and Sensor-Drift Robustness). Existing frontier RUAs assume calibrated point-estimate depth; Bayesian-RUA is orthogonal and plugs directly into their perception--action boundaries.}
\label{tab:frontier_pareto}
\small
\setlength{\tabcolsep}{4.0pt}
\resizebox{\textwidth}{!}{%
\begin{tabular}{llllcc}
\toprule
\textbf{System} & \textbf{Backbone / Access} & \textbf{Action Interface} & \textbf{Cost / Compute} & \textbf{Latency} & \textbf{Epistemic Calib?} \\
\midrule
OpenRUA~\citep{chu2026openrua} & Closed API (Frontier) & ROS~2 terminal / code & $\approx$\$10/ep & High (API) & No (point depth) \\
PyRUA-Lean~\citep{si2026pyrualean} & GPT-6 Astra (Closed) & Stateful Python cells & $\approx$\$0.79/ep & Multi-sec & No (point depth) \\
PEAR~\citep{tang2026pear} & Open 27B (Sim RL) & CoT $\to$ EEF pose & $\approx$50k H100-h & $\approx$4.3\,s/act & No (RGB-only CoT) \\
PyRUA-Coder~1.0~\citep{si2026pyruacoder} & Open 27B (RCR+RL) & Python cells + RCR & $\approx$12k H100-h & $\approx$0.9\,s/turn & No (point depth) \\
Fast-RUA~\citep{guo2026fastrua} & Open 4B--27B (SFT/RL) & 3D tool-calling Python & Local ($\sim$10\,h RL) & $<$1\,s/turn & No (point depth) \\
\midrule
\textbf{+ Bayesian-RUA (Ours)} & \textbf{Model-Agnostic Posterior Control} & \textbf{Thin epistemic adapter (Fast-RUA, PyRUA-Lean)} & \textbf{P1: 0 train / P2: LoRA} & \textbf{+40\,ms Step-0} & \textbf{Yes (Sub-2\,mm)} \\
\bottomrule
\end{tabular}%
}
\end{table*}

\section{Paired Qualitative Case Studies}
\label{app:cases}

\begin{figure*}[t]
  \centering
  \includegraphics[width=0.92\textwidth]{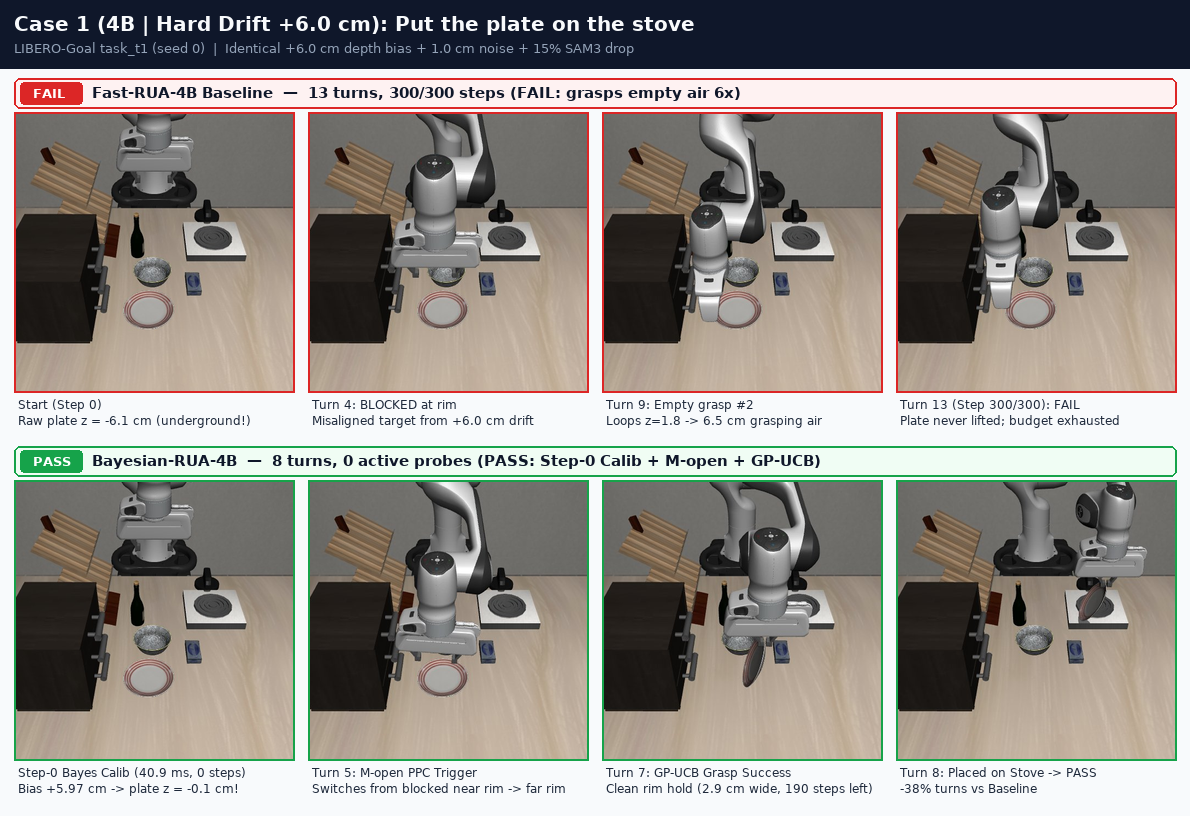}
  \caption{\textbf{Case~1 (Fast-RUA 4B, Hard-Drift $+6.0$\,cm, \texttt{libero\_goal\_t1} s0).} Baseline measures the plate $6.1$\,cm below the table and repeats six empty grasps until timeout (300/300 steps). Bayesian-RUA recovers $+5.97$\,cm at Step~0 ($40.9$\,ms), triggers M-open rim switching at Turn~5 after a near-rim contact block, and completes the rim grasp via GP-UCB in 8 turns ($-38\%$ turns).}
  \label{fig:case1}
\end{figure*}

\begin{figure*}[t]
  \centering
  \includegraphics[width=0.92\textwidth]{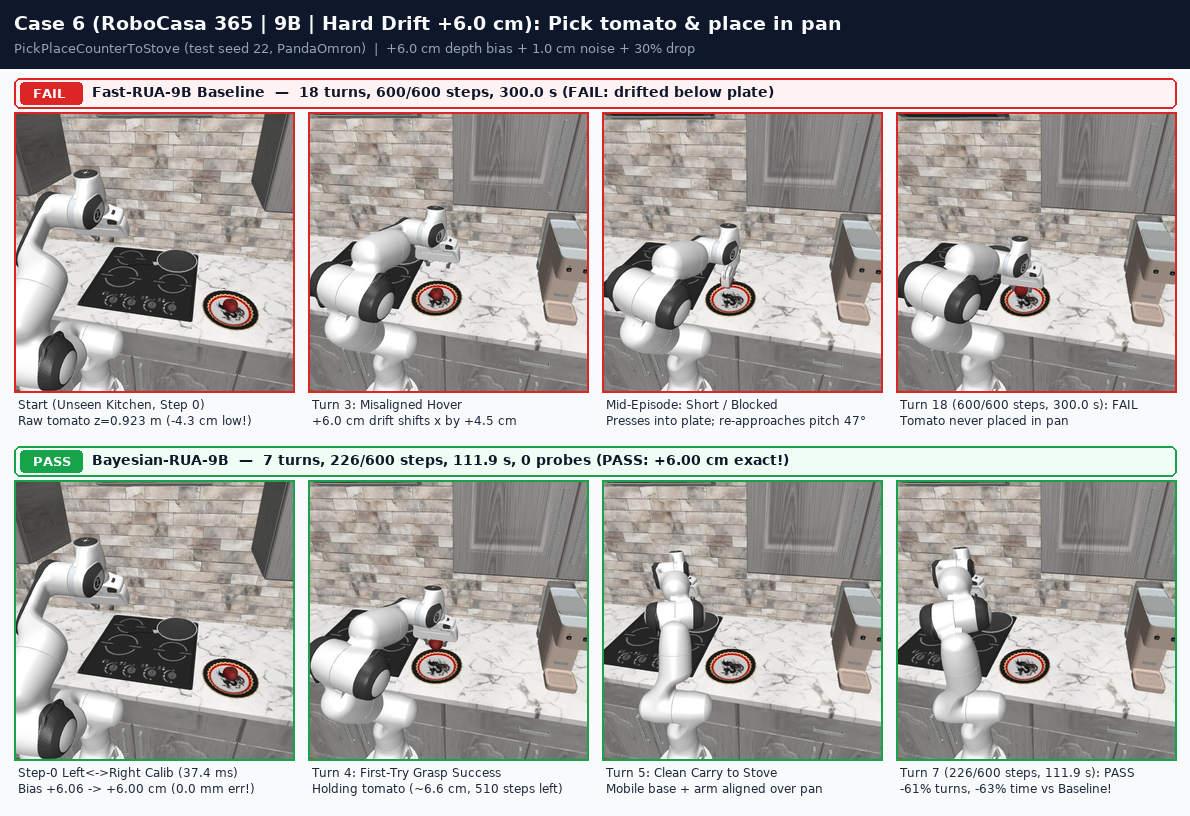}
  \caption{\textbf{Case~6 (Zero-Shot RoboCasa~365, 9B, Hard-Drift $+6.0$\,cm, \texttt{PickPlaceCounterToStove} test seed 22).} Wide-baseline \texttt{left}$\leftrightarrow$\texttt{right} Step-0 calibration recovers $+6.00$\,cm ($0.0$\,mm error) in $37.4$\,ms without RoboCasa tuning, shifting the tomato back onto the physical plate ($z=0.946$\,m) for a first-try grasp and $-63\%$ wall-time reduction.}
  \label{fig:case6}
\end{figure*}

\begin{figure*}[t]
  \centering
  \includegraphics[width=0.82\textwidth]{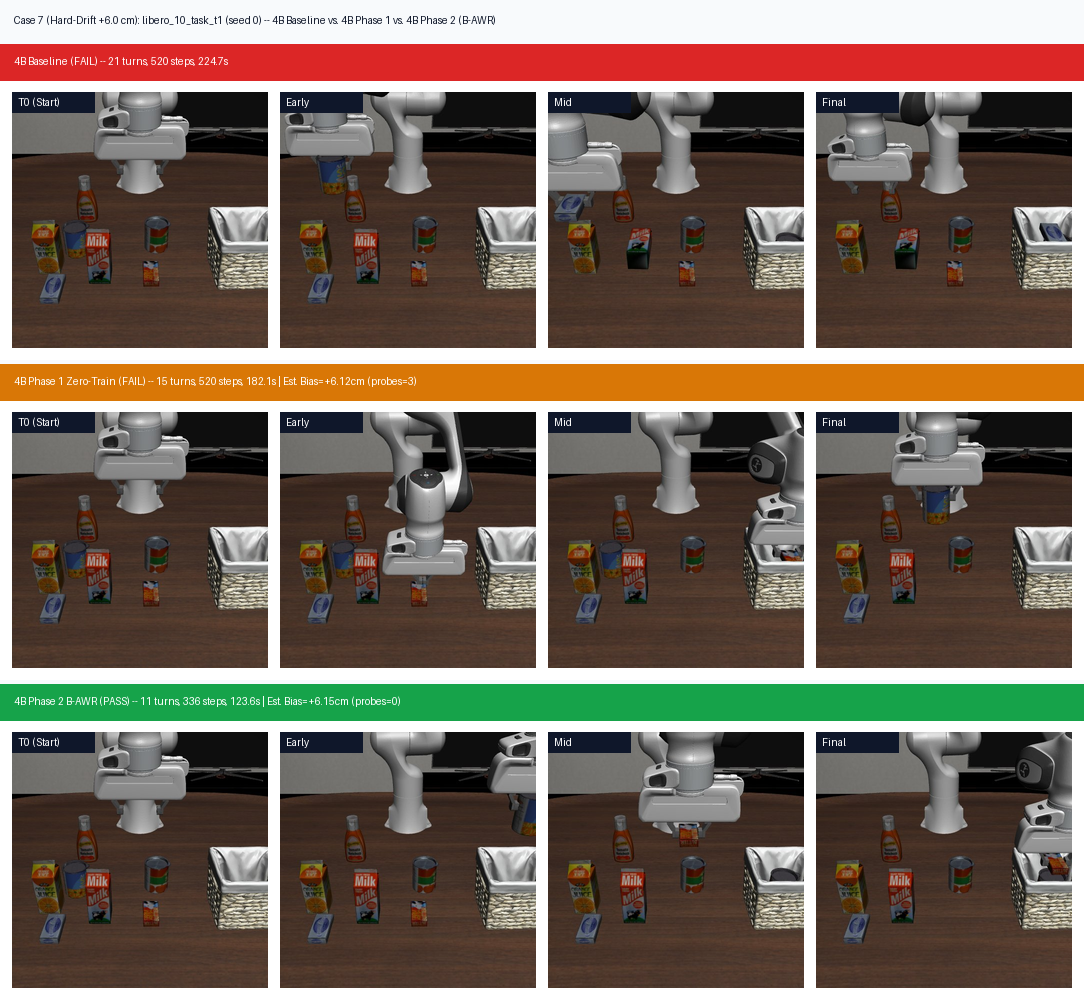}
  \caption{\textbf{Case~7 (Fast-RUA 4B Phase~2 B-AWR, Hard-Drift $+6.0$\,cm, \texttt{libero\_10\_t1} held-out seed 0).} Both Baseline (21 turns) and zero-training Phase~1 (15 turns, 3 probes) exhaust the 520-step budget on this dual-object task. Conditioned natively on \texttt{[BayesState]}, 4B Phase~2 executes cleanly with 0 probes and succeeds in 11 turns / 336 steps ($-48\%$ turns vs.\ Baseline).}
  \label{fig:case7}
\end{figure*}

\begin{figure*}[t]
  \centering
  \includegraphics[width=0.72\textwidth]{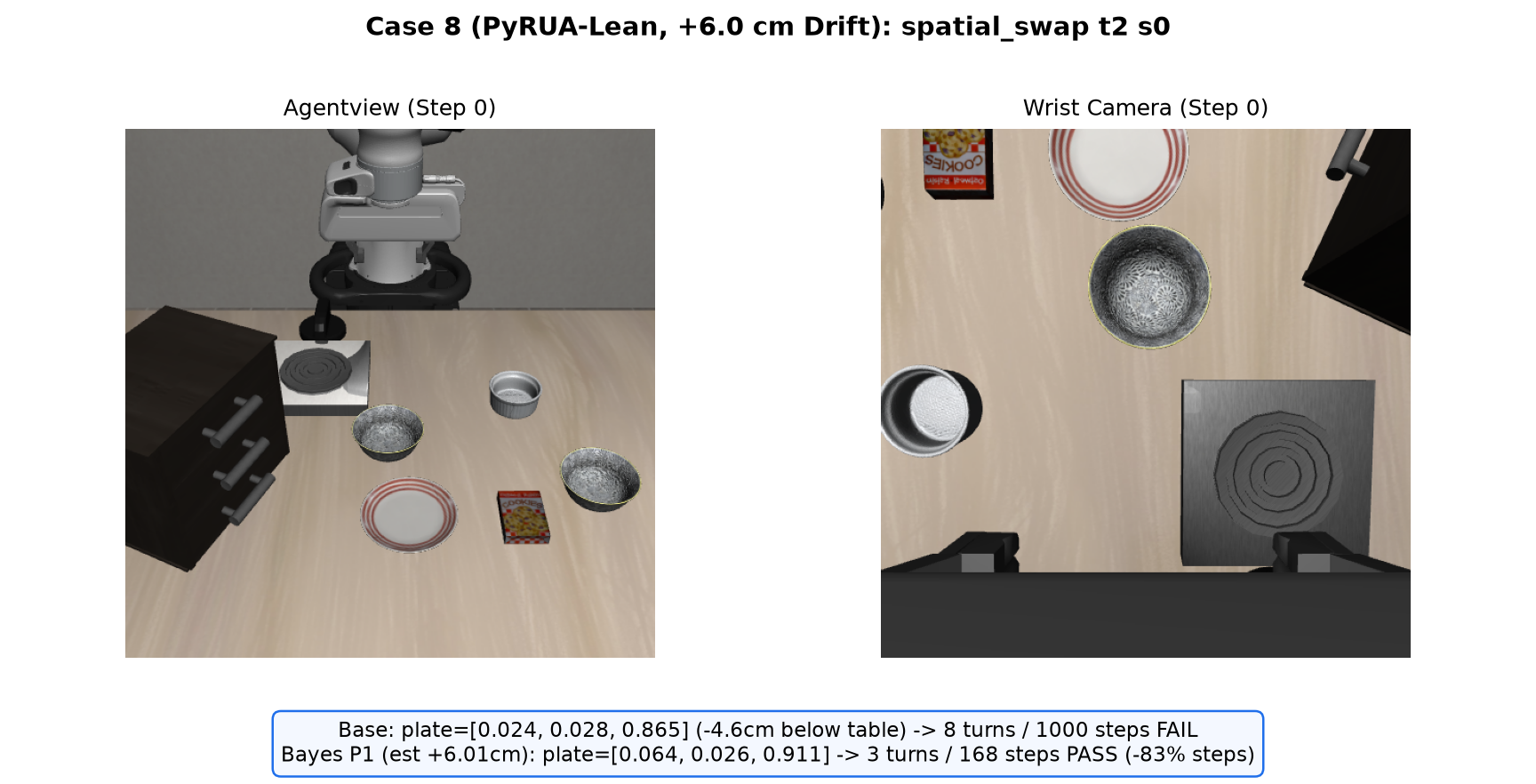}
  \caption{\textbf{Case~8 (Official \texttt{PyRUA-Lean}, Hard-Drift $+6.0$\,cm, \texttt{libero\_spatial\_swap\_t2} s0).} Unmodified \texttt{PyRUA-Lean} shifts the plate $-4.6$\,cm below the table and fails at 1,000 steps. Dropping in our zero-training Phase~1 core recovers $+6.01$\,cm ($0.1$\,mm error) at Step~0 and solves the episode in 3 cells / 168 steps ($-83.2\%$ steps, $-63.9\%$ wall time).}
  \label{fig:case8}
\end{figure*}

Table~\ref{tab:case_summary} indexes ten strictly paired qualitative cases spanning Fast-RUA (4B, 9B, Phase~2), unseen RoboCasa~365 kitchens, and \texttt{PyRUA-Lean}. Figures~\ref{fig:case1}--\ref{fig:case8} present four representative visual comparisons illustrating how Bayesian-RUA prevents catastrophic empty-grasp loops, generalizes zero-shot to wide-baseline stereo, internalizes \texttt{[BayesState]} in Phase~2, and transfers zero-training to \texttt{PyRUA-Lean}.

\begin{table*}[t]
\centering
\caption{\textbf{Summary of Ten Strictly Paired Qualitative Cases.} Every Baseline vs.\ Bayesian-RUA pair shares identical task, seed, initial state, checkpoint, and deterministically seeded sensor perturbation.}
\label{tab:case_summary}
\small
\setlength{\tabcolsep}{3.5pt}
\resizebox{\textwidth}{!}{%
\begin{tabular}{llllll}
\toprule
\textbf{Case} & \textbf{Harness / Model} & \textbf{Regime} & \textbf{Task (Seed)} & \textbf{Baseline $\to$ Bayesian-RUA} & \textbf{Primary Mechanism(s)} \\
\midrule
1 & Fast-RUA 4B & Hard ($+6$\,cm) & \texttt{goal\_t1} (s0) & FAIL (13t) $\to$ \bestmetric{PASS (8t)} & Step-0 Calib ($+5.97$) + M-open + GP-UCB \\
2 & Fast-RUA 4B & Hard ($+6$\,cm) & \texttt{object\_t1} (s0) & FAIL (19t) $\to$ \bestmetric{PASS (7t)} & Step-0 Calib + BED wrist probe ($-63\%$t) \\
3 & Fast-RUA 4B & Hard ($+6$\,cm) & \texttt{spatial\_t0} (s0) & FAIL (11t) $\to$ \bestmetric{PASS (7t)} & Consistent 3/3-seed layout recovery \\
4 & Fast-RUA 9B & Noisy ($+3.5$\,cm) & \texttt{goal\_t1} (s1) & FAIL (35t, 464s) $\to$ \bestmetric{PASS (5t, 49s)} & Prevents 27-turn loop ($9.5\times$ faster) \\
5 & Fast-RUA 9B & Hard ($+6$\,cm) & \texttt{goal\_t1} (s1) & FAIL (9t, 121s) $\to$ \bestmetric{PASS (5t, 64s)} & $0.5$\,mm error eliminates table jam \\
6 & RoboCasa 9B & Hard ($+6$\,cm) & \texttt{CounterToStove} (s22) & FAIL (18t, 300s) $\to$ \bestmetric{PASS (7t, 112s)} & Zero-shot L$\leftrightarrow$R stereo ($0.0$\,mm err) \\
7 & Fast-RUA 4B P2 & Hard ($+6$\,cm) & \texttt{libero\_10\_t1} (s0) & FAIL (21t/P1 15t) $\to$ \bestmetric{PASS (11t)} & \texttt{[BayesState]} + B-AWR (0 probes) \\
8 & PyRUA-Lean 4B & Hard ($+6$\,cm) & \texttt{spatial\_swap\_t2} (s0) & FAIL (8t, 1000s) $\to$ \bestmetric{PASS (3t, 168s)} & $+6.01$\,cm ($-83\%$ steps) \\
9 & PyRUA-Lean 4B & Hard ($-6$\,cm) & \texttt{object\_swap\_t2} (s1) & FAIL (4t, 567s) $\to$ \bestmetric{PASS (3t, 92s)} & Negative drift $-5.77$\,cm ($-84\%$ steps) \\
10 & PyRUA-Lean 4B & Hard ($+6$\,cm) & \texttt{goal\_swap\_t1} (s1) & FAIL (11t, 66c) $\to$ \bestmetric{PASS (2t, 13c)} & Calib ($+5.99$\,cm) + wrist fallback \\
\bottomrule
\end{tabular}%
}
\end{table*}

\end{document}